\pdfoutput=1
\documentclass[lettersize,journal]{IEEEtran}
\usepackage{amsmath,amsfonts}
\usepackage{array}
\usepackage[caption=false,font=normalsize,labelfont=sf,textfont=sf]{subfig}
\usepackage{textcomp}
\usepackage{stfloats}
\usepackage{url}
\usepackage{graphicx}
\usepackage{cite}
\usepackage{booktabs}
\usepackage{multirow}
\usepackage{amssymb}
\graphicspath{{./plots/}{./Fig/}}
\begin{document}

\title{Evaluating the Resilience of Quantized DNN Models under Microscaling Data Formats}


\author{Jinghao Wen,~\IEEEmembership{Student Member,~IEEE},
        Ruixuan Wang,
        Xianglong Yu,
        and Xun Jiao,~\IEEEmembership{Member,~IEEE}%
\thanks{Jinghao Wen, Ruixuan Wang, and Xun Jiao are with the
Department of Electrical and Computer Engineering, Villanova University,
Villanova, PA 19085 USA
(e-mail: jwen01@villanova.edu; rwang8@villanova.edu;
xun.jiao@villanova.edu).}%
\thanks{Xianglong Yu is with the School of Arts and Sciences,
University of Pennsylvania, Philadelphia, PA 19104 USA
(e-mail: yu03@sas.upenn.edu).}}

\pagestyle{plain}

\maketitle

\begin{abstract}
Microscaling (MX) data format is an emerging quantized precision representation in deep neural networks (DNNs) through block-wise shared scaling and low-bit element representations. While demonstrated to reduce memory and computation cost of DNNs, there is little study on the impact of soft errors on MX-quantized models. In this paper, we present MXEI, a soft error evaluation framework that enables systematic fault injection and resilience analysis for DNN models quantized with MX data formats. Using MXEI, we conduct large-scale bit flip fault injection experiments across six MX formats and twenty-one models spanning image classification, semantic segmentation, object detection, natural language understanding, and large language model workloads. Our results show that soft error resilience is strongly dependent on the numerical format. While MXFP8 can exhibit substantial degradation under increasing bit error rates, MXFP6 and MXINT8 consistently provide significantly stronger resilience than conventional FP16, BF16, and FP8 formats while maintaining competitive error-free performance. We further observe that numerical format has a stronger impact on resilience than model scale for the evaluated LLMs, and that component-level sensitivity becomes pronounced under vulnerable formats such as MXFP8. These findings demonstrate that numerical format selection is an important design dimension for jointly improving efficiency and reliability in quantized AI systems.
\end{abstract}



\section{Introduction}
\IEEEPARstart{T}{he} rapid evolution of AI systems has significantly
increased the demand for both memory and computational resources, while the
key performance bottlenecks within are increasingly shifting to memory
bandwidth~\cite{gholami2024ai}. This challenge is further exacerbated by the
increasing deployment of AI workloads on edge devices and mobile
platforms~\cite{li2024flexnn,lin2022device,lin2024awq}, which have limited
on-chip memory capacity and bandwidth.

To address these constraints, various deep neural network (DNN) optimization
approaches have been proposed to improve the memory and computational
efficiency of DNN
models~\cite{rouhani2023microscaling,frantar2022gptq,chen2025efficientqat,wang2025mxblas}.
Recently, the post-training quantization (PTQ) strategy utilizing
microscaling (MX) format~\cite{rouhani2023microscaling} has emerged as a
promising solution. The MX quantization demonstrates strong scaling
capabilities, particularly when applied to large-scale models such as vision
transformers and language models, enabling significant reductions in memory
usage while having negligible influence on model accuracy. In response to the
requirement for efficient and standardized numerical formats, several
hyperscalers, including NVIDIA, Meta, and Microsoft, propose and standardize
the MX format as a direct-cast alternative to the conventional FP32
format~\cite{rouhani2023microscaling,lo2024nanoscaling}.

However, the increasing complexity and heterogeneity of AI accelerators
necessitate the characterization and understanding of AI model resilience to
soft errors~\cite{mudigere2022software,tian2024sophisticated,guo2023software},
particularly for safety-critical applications in edge computing scenarios. In
modern edge computing circumstances, where error correction mechanisms are
often relaxed for efficiency, even minor soft errors can result in severe
performance degradation or system
failures~\cite{garrett2024soft,abich2024early}. Despite MX quantization
offering significant improvements in computational efficiency and storage
reduction, its error resilience remains unexplored. Although prior work
exhibits that DNN models gain certain error resilience through
quantization~\cite{reagen2018ares,hong2019terminal,li2020defending}, our
experiments reveal that MX quantization can compromise the error resilience
even with reduced bit-width. Notably, existing MX quantization methods have
not considered soft error resilience. To this end, the deployment in
safety-critical or large-scale circumstances remains risky without a
comprehensive understanding of how the MX format quantized models respond to
soft errors.

This concern is especially acute for computer vision models and language models deployed on
resource-constrained and reliability-sensitive hardware platforms, such as
edge devices, embedded accelerators, and autonomous
systems~\cite{xue2023soft,liu2024lightweight,wen2023humanoid}. Prior efforts
typically address efficiency and robustness in isolation: model compression
targets efficiency, whereas fault-tolerance mechanisms such as redundancy and
error-correction codes target robustness, each relying on additional hardware
or algorithmic redundancy that introduces nontrivial
overhead~\cite{rakin2019bit,dong2023one}. This separation motivates us to
examine whether a single, lightweight design choice, the numerical data
format itself, can jointly improve efficiency and robustness for deployed
models across multiple tasks.

This paper is extended on top of a previous version~\cite{wen2026improving}, which focused exclusively on computer vision workloads and introduced CVFI for evaluating the soft-error resilience of MX-quantized vision models. This work substantially extends the preliminary study in both scope and methodology. Specifically, we develop MXEI as a generalized MX fault-injection and evaluation framework, expand the evaluation from vision models to 21 models, and further conduct component-wise analysis of LLMs under multiple MX formats. These extensions enable a broader characterization of how numerical format, model architecture, model scale, and internal components jointly affect the soft-error resilience of MX-quantized AI systems.

In this paper, we systematically investigate and evaluate the resilience of MX quantized models under soft errors. To the best of our knowledge, this is the first systematic cross-domain study of soft-error resilience in MX-quantized AI models spanning vision, NLU, and LLM workloads. The main contributions of our paper are as follows:
\begin{itemize}
\item We design and implement MXEI, the first generalized soft-error evaluation framework supporting systematic cross-domain resilience analysis of MX-quantized AI models. MXEI supports multiple MX representations and enables large-scale bit-level fault injection that is not natively supported by existing DNN fault-injection tools.

\item Leveraging MXEI, we conduct a comprehensive resilience study across six MX formats and 21 models spanning image classification,
semantic segmentation, object detection, natural language understanding, and LLMs. Our results show that soft error resilience is strongly dependent on the numerical format. For example, MXFP6 and MXINT8 consistently outperform conventional FP16, BF16, FP8, and MXFP8 formats while maintaining
competitive error-free performance.

\item We further characterize resilience across models and components under MX data formats. Results reveal distinct architecture-dependent sensitivity patterns, while the experiments on LLMs show that numerical format has a stronger influence on resilience than model scale. At the component level, MXFP8 exposes pronounced sensitivity differences, with MLP layers being the most vulnerable and embedding layers comparatively more resilient, whereas MXFP6 and MXINT8 largely suppress such component-level
degradation. 
\end{itemize}

\section{Related Work}
\subsection{Soft Error Resilience}
Soft errors could corrupt data stored in memories or processed by computational units. As Deep Neural Networks (DNNs) are increasingly deployed in safety-critical applications, such as autonomous driving, medical diagnosis, and intelligent edge systems, understanding their intrinsic resilience to such transient faults has become increasingly important. Even a small numerical perturbation in model parameters or intermediate computations may propagate across multiple layers, resulting in incorrect predictions, unstable outputs, or complete model failure.
Soft errors can originate from diverse hardware and environmental sources. For instance, radiation-induced particle strikes, temperature variations, and electrical noise can cause transient bit flips in device memories, including GPU DRAM~\cite{sullivan2021characterizing}. Meanwhile, aggressive voltage scaling, which is commonly employed to improve the energy efficiency of AI accelerators, may introduce timing violations and data corruption in on-chip SRAM without generating explicit hardware warnings~\cite{ganapathy2019killi}. The vulnerability of modern AI systems is further increased by their large parameter sizes and intensive memory access patterns, since a larger number of stored bits naturally creates a larger fault-exposure surface. Moreover, edge and embedded platforms may employ limited error-protection mechanisms due to stringent constraints on energy consumption, memory capacity, and implementation cost.

A variety of hardware- and system-level fault-tolerance techniques have been developed to mitigate soft errors. Error-correcting codes (ECC) are widely used in memories to detect and correct bit-level corruption. Conventional ECC schemes are effective against common single-bit faults, but may be insufficient for correcting multi-bit errors or faults occurring outside protected memory structures~\cite{stutz2022random}. Triple Modular Redundancy (TMR) improves reliability by executing three identical copies of a computation and determining the final result through majority voting~\cite{lyons1962use}. Although redundancy-based techniques provide strong protection, they can introduce substantial storage, computational, and energy overheads, which limits their applicability to large-scale DNN inference and resource-constrained edge systems.

At the model level, previous studies have investigated the vulnerability of DNNs by injecting faults into model parameters, activations, and intermediate computations. In the computer vision domain, both intentional bit-flip attacks and naturally occurring transient faults have been shown to significantly degrade image classification, semantic segmentation, and object detection performance~\cite{rakin2019bit,dong2023one}. These studies demonstrate that the impact of a fault depends not only on the number of corrupted bits, but also on the affected bit position, numerical representation, network architecture, and model component. In particular, bit flips affecting sign or exponent fields in floating-point representations may produce extremely large values, NaN, or infinity, which can rapidly propagate through subsequent layers and cause catastrophic output corruption.

\subsection{Parameter Quantization}

Quantization reduces the memory footprint, memory bandwidth demand, and
computational cost of DNNs by representing model parameters and activations
with low-bit numerical formats. Compared with FP32, reduced-precision formats
allow more data to be stored and transferred within the same hardware budget
and enable more efficient arithmetic operations on modern accelerators.
Floating-point formats such as FP16, BF16~\cite{kalamkar2019study}, and
FP8~\cite{micikevicius2022fp8} have therefore been widely adopted due to their
broad hardware and software support. However, different allocations of
exponent and mantissa bits lead to different trade-offs among numerical
precision, dynamic range, model accuracy, and hardware efficiency.

Existing quantization techniques can generally be divided into post-training
quantization (PTQ) and quantization-aware training (QAT). PTQ converts a
pretrained model into a low-precision representation without retraining,
making it particularly attractive for large-scale models. For example,
GPTQ~\cite{frantar2022gptq} uses approximate second-order information to
reduce weight quantization error, while AWQ~\cite{lin2024awq} identifies and
protects activation-sensitive weights through appropriate scaling. In
contrast, QAT incorporates quantization effects during model optimization,
allowing model parameters to adapt to the target numerical format. Approaches
such as EfficientQAT~\cite{chen2025efficientqat} further reduce the training
and memory overhead of QAT, enabling accurate low-bit deployment of large
models. Although these methods achieve substantial efficiency improvements,
their primary objective is to preserve error-free model accuracy rather than
to improve resilience against hardware faults.

More recently, block-scaled numerical formats have emerged as a promising
direction for efficient AI computation. The microscaling (MX)
specification~\cite{rouhani2023microscaling} assigns a shared exponent or
scaling factor to a block of values, while each element is represented using a
low-bit integer or floating-point format. By amortizing the exponent overhead
across multiple elements, MX formats provide favorable trade-offs among
storage cost, numerical range, and computational efficiency. Related designs,
including NxFP~\cite{lo2024nanoscaling} and micro-scaled GEMM
libraries~\cite{wang2025mxblas}, further extend block-scaled computation
through more compact numerical representations and optimized hardware
implementations.

Quantization may also influence the propagation and impact of soft errors.
Prior studies show that low-precision formats can provide implicit resilience
by restricting the representable dynamic range and limiting the magnitude of
corrupted parameters~\cite{hong2019terminal,li2020defending,tambe2020algorithm}.
However, such resilience is strongly dependent on the underlying numerical
representation. In conventional floating-point formats, a bit flip in the
exponent field may produce an extremely large value, NaN, or infinity, whereas
a mantissa-bit error typically results in a smaller numerical deviation. MX
formats introduce additional fault characteristics because errors may affect
either individual low-bit elements or the scale shared by an entire block.
Consequently, resilience observations obtained from conventional integer and
floating-point formats cannot be directly generalized to MX quantization.

\begin{table}[t]
\centering
\caption{Comparison of representative DNN fault-injection frameworks.}
\label{tab:fi_comparison}
\scriptsize
\setlength{\tabcolsep}{4.0pt}
\renewcommand{\arraystretch}{1.08}
\begin{tabular}{lccc}
\toprule
\textbf{Framework} &
\textbf{Low-bit} &
\textbf{MX} &
\textbf{Evaluation Scope} \\
\midrule
Ares~\cite{reagen2018ares}
& Limited & -- & FC/CNN/GRU \\

PyTorchFI~\cite{mahmoud2020pytorchfi}
& -- & -- & General DNN \\

GoldenEye~\cite{mahmoud2022goldeneye}
& \checkmark & -- & Numerical formats \\

CVFI~\cite{wen2026improving}
& \checkmark & \checkmark & Vision \\

\textbf{MXEI}
& \checkmark & \checkmark & \textbf{Vision/NLU/LLM} \\
\bottomrule
\end{tabular}
\end{table}

Existing fault-injection frameworks provide complementary capabilities for evaluating DNN reliability, as summarized in Table~\ref{tab:fi_comparison}. Ares~\cite{reagen2018ares} provides a lightweight framework for studying fault tolerance across multiple DNN architectures, while PyTorchFI~\cite{mahmoud2020pytorchfi} offers a general runtime perturbation interface for PyTorch-based DNNs. GoldenEye~\cite{mahmoud2022goldeneye} further incorporates numerical-format awareness and supports fault injection across conventional and emerging representations, including floating-point, fixed-point, integer, and block floating-point formats. However, these general-purpose frameworks do not natively support the MX representations considered in this work.

Our preliminary CVFI framework~\cite{wen2026improving} introduced MX-aware fault injection for computer vision workloads, whereas MXEI generalizes this methodology to systematic cross-domain resilience evaluation spanning vision, NLU, and LLM workloads. This extension enables us to characterize format-wise resilience together with the effects of model architecture, model scale, and internal components under MX quantization.

\section{Methodology}
\subsection{Error Injection Simulation and Error Model}
We adopt the widely adopted error model for soft errors resilience, which manifested as random bit flips, align with existing works~\cite{reagen2018ares, mahmoud2020pytorchfi}. To be
specific, we utilize the random bit flips error model under certain bit error
rates (BERs), then randomly inject soft errors in the MX format quantized
model parameters within the on-chip SRAM of DNN accelerators. Under this
error model, the bit position can flip between ``0'' and ``1'', resulting in
numerical deviations in the affected data values.

In this paper, we conduct bit flip error injection simulations to evaluate the resilience of various models under the impact of soft errors. However,
conventional deep learning frameworks (e.g., PyTorch) and existing error injection
tools~\cite{mahmoud2020pytorchfi, mahmoud2022goldeneye} lack support for operations on the MX quantization formats, making the error injection for MX data formats non-trivial. To enable a flexible and plug-and-play soft error resilience evaluation on MX quantization format,
similar to prior research~\cite{tambe2020algorithm,mahmoud2022goldeneye}, we
propose a tensor-wise error injection framework that leverages
hardware-supported data formats to represent MX-quantized values. 

\begin{figure}[!t]
\centering
\subfloat[MXEI framework overview]{%
  \includegraphics[width=0.4\textwidth]{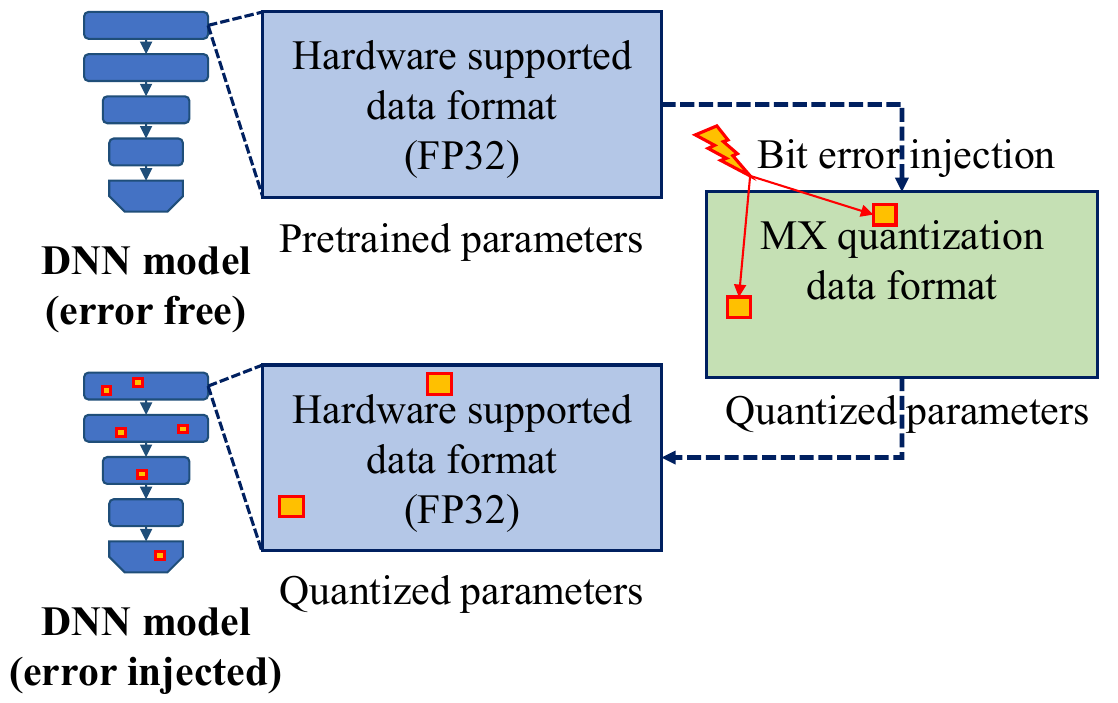}%
  \label{fig:mxei_framework}}
\hfil
\subfloat[MXFP4 mapping graph]{%
  \includegraphics[width=0.4\textwidth]{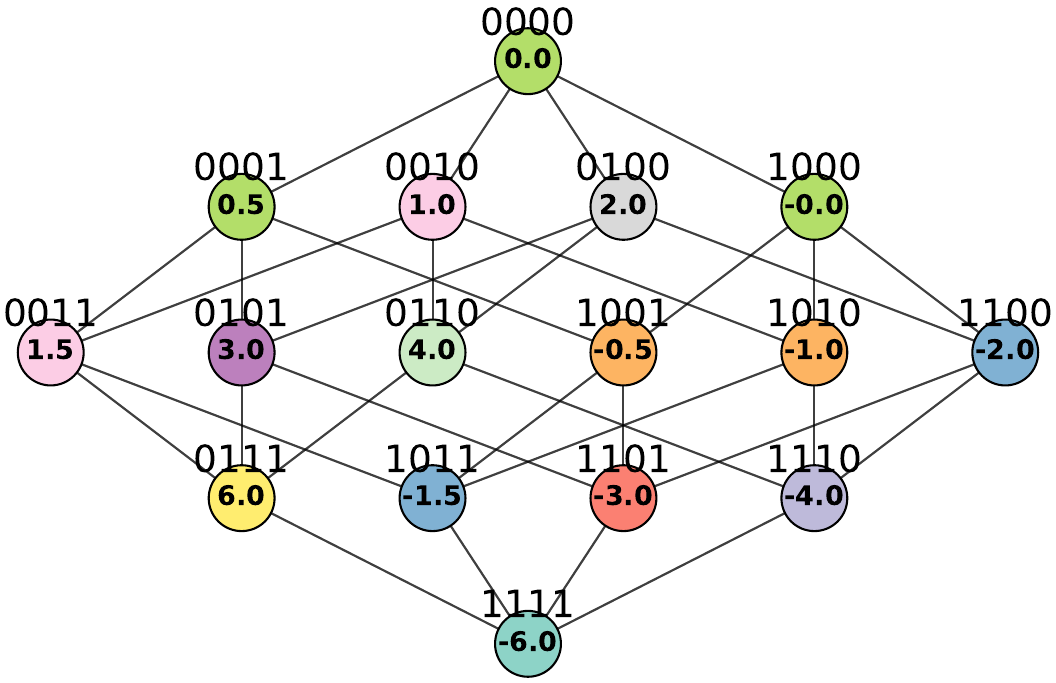}%
  \label{fig:mxfp4_graph}}
\caption{(a) Overview of the MXEI framework and (b) MXFP4 data
representation.}
\label{fig:mxei_overview}
\end{figure}

As illustrated in Figure~\ref{fig:mxei_overview}(a), we first generate different mapping graphs for various MX data formats, and quantize the parameter values in CPU/GPU-supported format (FP32) to different MX formats~\cite{rouhani2023microscaling} through PTQ. Then, we inject bit flip errors under specific BERs and subsequently convert the error-injected values back to hardware-supported data formats. The proposed graph-based method can seamlessly integrate into the PyTorch framework without modifying the source code or computational flow of PyTorch models. To support flexible error injection in different MX formats with diverse bit-widths(e.g., 8-bit, 6-bit, and 4-bit), we adopt a graph-based mapping approach that relates the MX quantized values to their binary codes under variant bit-widths, eliminating the frequent binary encoding procedure. For instance, the mapping graph for the MXFP4 data format is shown in Figure~\ref{fig:mxei_overview}(b).


\subsection{Categories of Soft Errors}
The soft errors can be classified into two categories based on the resulting
value deviation after the bit flips occur: exceptional error and
unexceptional error. The exceptional errors indicate the extreme values after
bit flips are injected, such as NaN or Inf values, which are rare in the AI
model parameter. On the other hand, unexceptional errors indicate that the
bit flips modify the data value within the dynamic ranges. It is worth
mentioning that MXFP8 can also introduce exceptional errors like Not-a-Number
(NaN) or infinity (Inf) values, as denoted in Table~\ref{tab:range1}.

\begin{table}[!t]
\caption{The Dynamic Range and Number of NaN/Inf Representations in Various MX
Formats\label{tab:range1}}
\centering
\begin{tabular}{cccc}
\toprule
\textbf{MX Format} & \textbf{Dynamic Range} & \textbf{\# of NaN} & \textbf{\# of Inf} \\
\midrule
MXFP8(E5M2)  & $[-57344, 57344]$   & 6 & 2 \\
MXFP8(E4M3)  & $[-448, 448]$       & 2 & 0 \\
MXFP6(E3M2)  & $[-28, 28]$         & 0 & 0 \\
MXFP6(E2M3)  & $[-7.5, 7.5]$       & 0 & 0 \\
MXFP4(E2M1)  & $[-6, 6]$           & 0 & 0 \\
MXINT8       & $[-127/64, 127/64]$ & 0 & 0 \\
\bottomrule
\end{tabular}
\end{table}

In contrast, MXFP4, MXFP6, and MXINT8 can only introduce unexceptional errors
after bit flipping since these data formats cannot represent extreme
values~\cite{rouhani2023microscaling}. While lower bit-width formats and
limited dynamic range can avoid exceptional errors, the resulting
unexceptional errors are less harmful but more challenging to detect.

\begin{table}[t]
\caption{Representative Error-Rate Regimes Reported for Memory Systems}
\label{tab:ber_real_world}
\centering
\small
\begin{tabular}{lc}
\toprule
\textbf{Hardware Condition} & \textbf{Reported Error Rate} \\
\midrule
SRAM reliable-operation criterion
& $\lesssim 10^{-9}$ BER~\cite{zimmer2012sram} \\

Voltage-scaled SRAM
& $10^{-9}$--$10^{-2}$ BER~\cite{dimauro2020always} \\

Radiation-exposed SRAM in LEO
& $\sim10^{-6}$ upsets/bit/day~\cite{underwood2003radiation} \\
\bottomrule
\end{tabular}
\end{table}

Correspondingly, reported memory error rates can span several orders of
magnitude depending on the device technology, operating voltage, and
environment. For example, SRAM designs commonly target bit-failure
probabilities below approximately $10^{-9}$ for reliable
operation~\cite{zimmer2012sram}, whereas aggressive voltage scaling can
increase the measured SRAM BER from below $10^{-9}$ to as high as
$10^{-2}$~\cite{dimauro2020always}. Radiation-exposed memories can also
experience substantially elevated upset rates; commercial SRAM devices
operated in low-Earth orbit have been reported to exhibit rates on the
order of $10^{-6}$ upsets/bit/day~\cite{underwood2003radiation}. Motivated
by these observations, we evaluate BERs from $10^{-9}$ to $10^{-4}$ to
cover low-error operating points as well as progressively elevated fault
regimes, rather than to model a single specific hardware environment.

\section{Experimental Setup}
We select twenty-one different Vision, NLP and LLM models across five main
tasks in DNN applications, including image classification, semantic
segmentation, object detection, natural language understanding (NLU) and
massive multitask language understanding (MMLU) tasks. Table~\ref{tab:base} denotes the number of
parameters and the corresponding error-free accuracy of the original DNN
model~\cite{torchvision2016,wolf2019huggingface}. In particular, for the
image classification task, we evaluate five convolutional neural network
(CNN) models~\cite{he2016deep,huang2017densely,howard2017mobilenets} and three
transformer models~\cite{dosovitskiy2020image,liu2021swin} based on the
ImageNet benchmark~\cite{russakovsky2015imagenet}. For the semantic
segmentation task, we test three widely-adapted models, including
DeepLabV3~\cite{chen2017rethinking}, FCN~\cite{long2015fully} and
LRASPP~\cite{howard2019searching} based on the COCO
dataset~\cite{lin2014microsoft}.
Beyond classification and segmentation, and following the deployment-oriented
evaluation of the CV workloads, we additionally consider the object detection
task on the COCO benchmark~\cite{lin2014microsoft}, evaluating three
representative detection frameworks, Faster R-CNN~\cite{ren2015faster},
FCOS~\cite{tian2019fcos}, and RetinaNet~\cite{lin2017focal}, which output
both bounding-box coordinates and class-confidence scores and are therefore
particularly sensitive to numerical perturbations.
For NLU applications, we employ four widely adopted language models, including
BERT~\cite{devlin2019bert}, DistilBERT~\cite{sanh2019distilbert},
RoBERTa~\cite{liu2019roberta}, and the GPT-2 model~\cite{radford2019language},
and evaluate based on the GLUE benchmark~\cite{wang2018glue}, namely SST-2 for sentiment classification and QNLI for natural language inference. For massive
multitask processing, we choose three popular LLaMA models with different
sizes~\cite{dubey2024LLaMA} based on the Massive Multitask Language
Understanding (MMLU) benchmark~\cite{hendrycks2020measuring}. All the models
are pretrained in the standard FP32 data format and retrieved from the public
model hubs such as PyTorch~\cite{torchvision2016} and Hugging Face
models~\cite{wolf2019huggingface}. These models under different quantization
formats are injected with soft error, in the format of different error rates,
to evaluate the resilience of MX quantized models. To better illustrate the
severe impact of soft errors on model robustness, the segmentation
performance of FCN under different error rates is presented in
Fig.~\ref{fig:seg_visual}. It can be observed that, compared to FP32,
most quantized formats exhibit noticeable degradation in segmentation quality.

\begin{table}[!t]
\caption{Baseline Performance of Different Vision and Language Models in FP32
Data Format\label{tab:base}}
\centering
\begin{tabular}{lcc}
\toprule
\textbf{Model} & \textbf{\#Params} & \textbf{Accuracy (\%)} \\
\midrule
Swin        & 87.9M  & 88.45 \\
ViT\_Base   & 86.6M  & 85.70 \\
ViT\_Large  & 304.3M & 85.45 \\
ResNet18    & 11.7M  & 76.23 \\
ResNet50    & 25.6M  & 82.98 \\
ResNet101   & 44.5M  & 87.66 \\
DenseNet    & 44.5M  & 87.66 \\
MobileNet   & 5.5M   & 80.25 \\
\midrule
DeepLabV3   & 42.0M  & 66.40~(mIoU) \\
FCN         & 35.3M  & 60.50~(mIoU) \\
LRASPP      & 3.2M   & 57.90~(mIoU) \\
\midrule
Faster R-CNN & 43.7M & 51.40~(mAP) \\
RetinaNet    & 38.2M & 44.86~(mAP) \\
FCOS         & 32.3M & 42.44~(mAP) \\
\midrule
BERT        & 109.48M & 85.65 \\
GPT-2        & 124.44M & 82.41 \\
DistilBERT  & 66.95M  & 81.57 \\
RoBERTa     & 124.65M & 88.60 \\
\midrule
LLaMA-3.2-1B & 1.23B & 32.20 \\
LLaMA-3.2-3B & 3.21B & 58.00 \\
LLaMA-3.1-8B & 8.03B & 66.70 \\
\bottomrule
\end{tabular}
\end{table}

Furthermore, the resilience to soft errors varies substantially across
different quantization formats. Specifically, the MXFP6, MXFP4 and MXINT8
formats demonstrate strong robustness, maintaining stable segmentation
performance even under relatively high error rates. We note, however, that
although MXFP4 benefits from the same bounded-range mechanism, its
error-free accuracy is already severely degraded by quantization itself (see
Observation~1); its robustness therefore does not translate into a viable
deployment choice, and our recommended formats remain MXFP6 and MXINT8. In contrast, the
remaining formats experience abrupt performance collapse once the error rate
exceeds a certain threshold, leading to severe semantic inconsistency or
complete failure in class prediction.

\begin{figure*}[!t]
\centering
\subfloat[Image classification]{\includegraphics[width=0.49\textwidth]{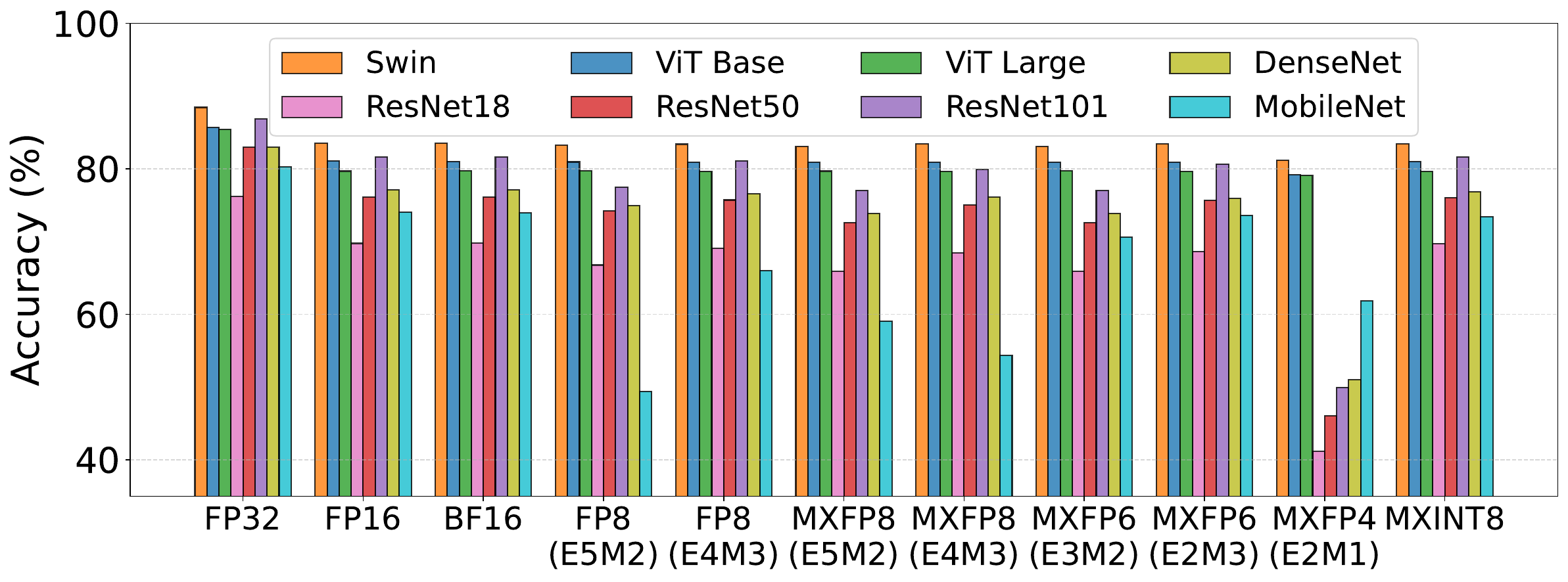}\label{fig:cv_acc}}
\hfil
\subfloat[Semantic segmentation]{\includegraphics[width=0.49\textwidth]{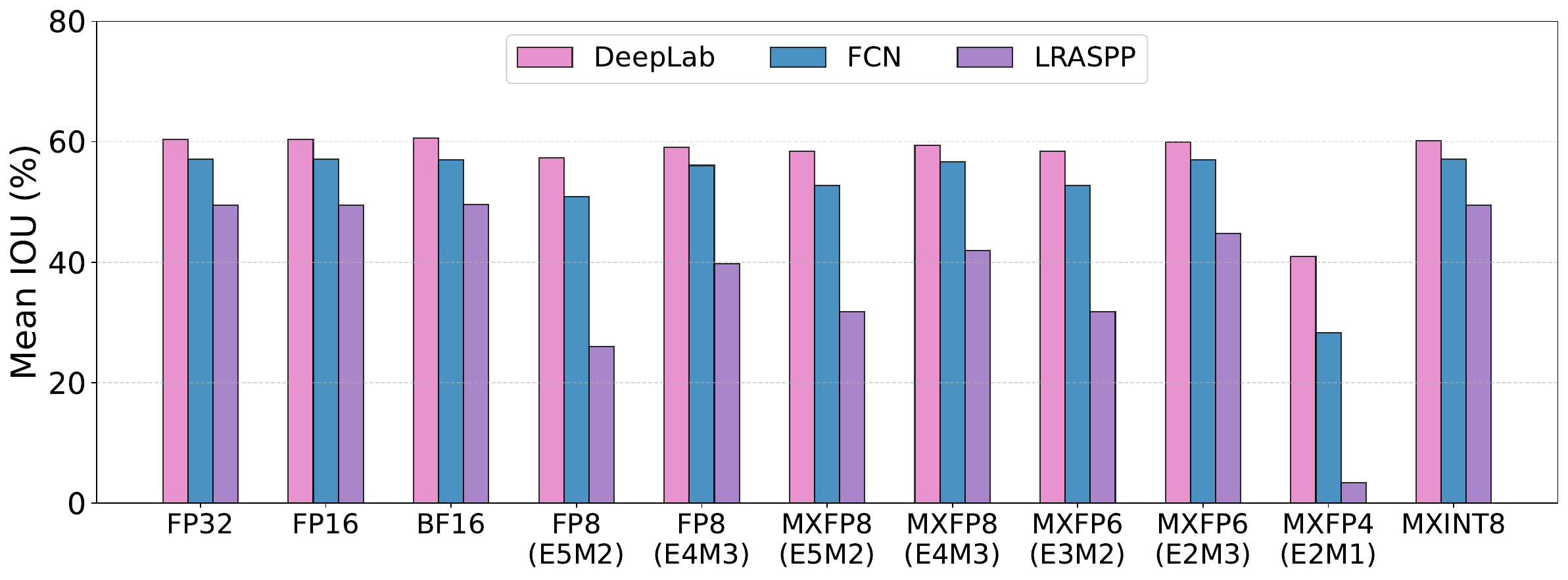}\label{fig:ss_iou}}\\
\subfloat[Object detection]{\includegraphics[width=0.33\textwidth]{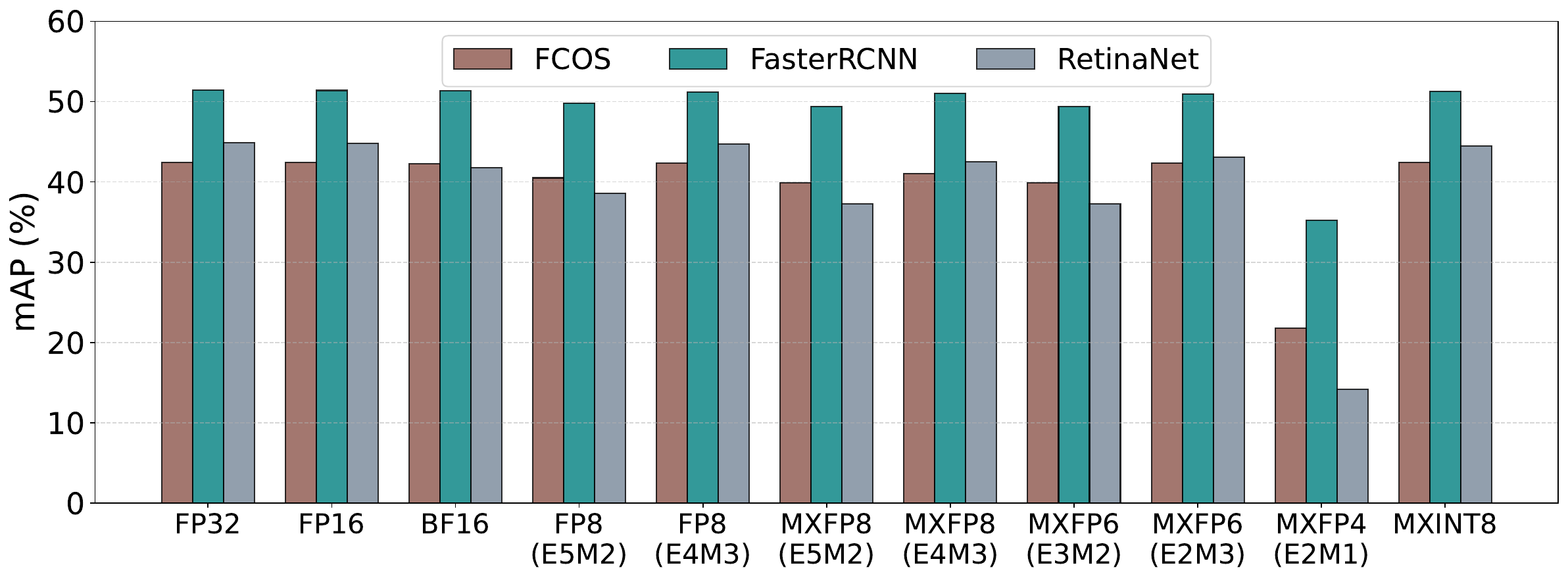}\label{fig:obj_acc}}
\hfil
\subfloat[Natural language understanding]{\includegraphics[width=0.33\textwidth]{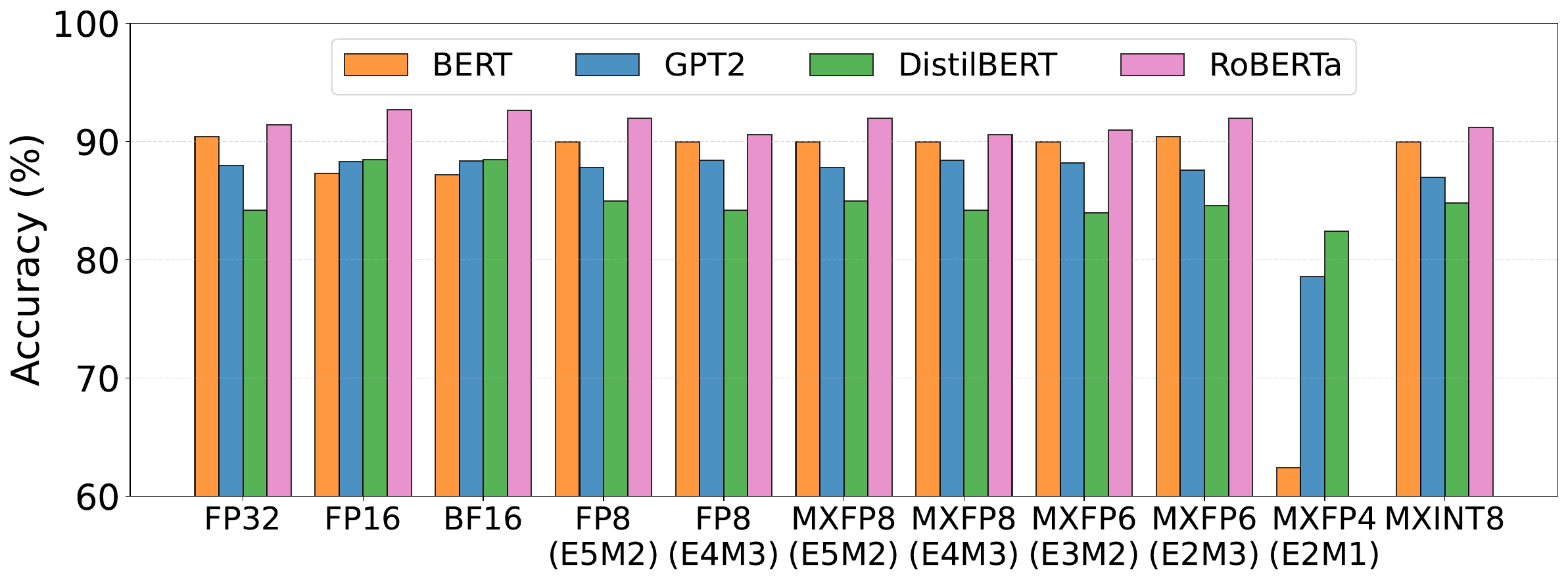}\label{fig:nlp_acc}}
\hfil
\subfloat[Generative AI]{\includegraphics[width=0.33\textwidth]{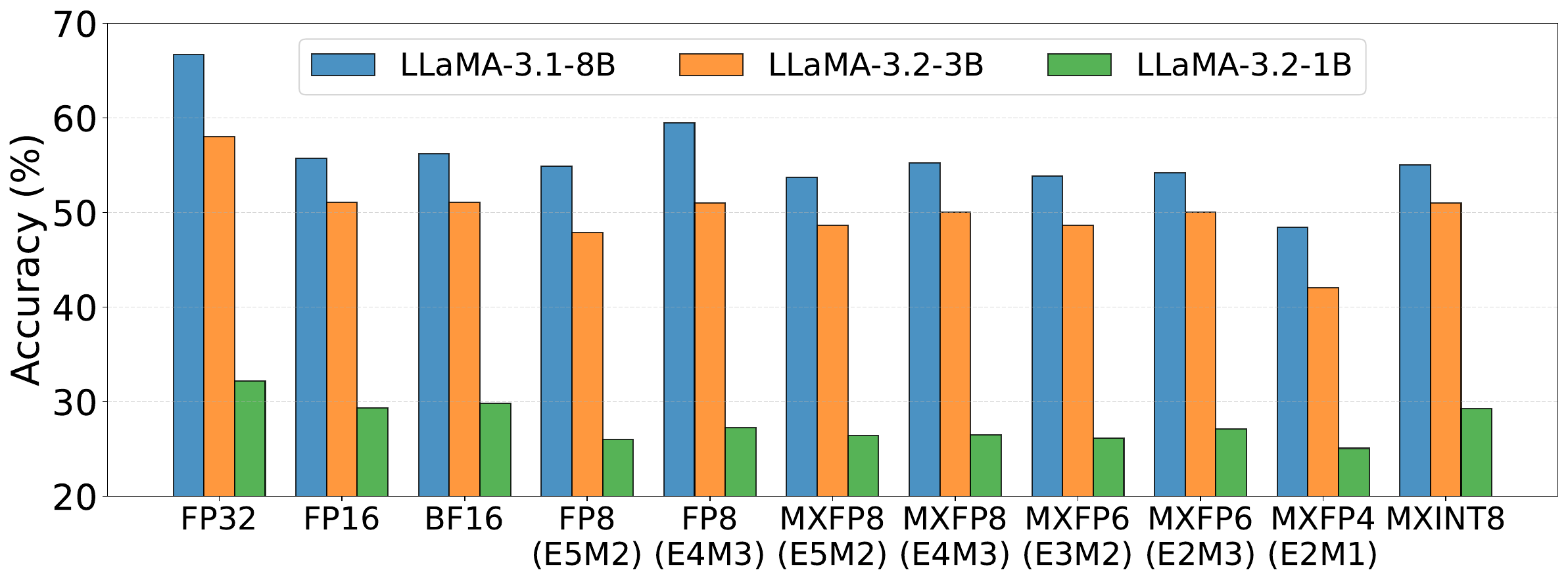}\label{fig:LLM_baseline}}
\caption{Baseline predictive performance of DNN models with different
quantization formats.}
\label{fig:base}
\end{figure*}

In this paper, we utilize the 16-bit floating-point (FP16), brain floating point (BF16)~\cite{kalamkar2019study}, and 8-bit floating-point (FP8)~\cite{micikevicius2022fp8} data formats as our baseline, as these are
widely adopted and implemented quantization formats with broad support of
hardware and software. The baseline accuracy comparisons for quantized models
across different data formats are shown in Fig.~\ref{fig:base}. We use accuracy drop ratio to evaluate the resilience of
different quantized DNN models under error injected in model weight parameters
under different levels of bit error rate (BER) in a normalized manner. For a
fair comparison, we set the BER range to $[10^{-9}, 10^{-4}]$ across all
models and benchmarks, and we iteratively run all experiments three times to
avoid experimental bias.

\section{Experimental Results}
\subsection{Baseline Accuracy Deviation Evaluation }
\noindent\textbf{Observation 1: MX quantization formats demonstrate a similar level of quantization accuracy deviations compared to the conventional quantization format under PTQ.}

Before the error injection simulation, we first evaluate the baseline accuracy of different quantized DNN models across diverse data formats, as illustrated in Figure~\ref{fig:base}. Here, we employ the direct-cast inference scheme~\cite{rouhani2023microscaling}. We can observe that the MXFP4 quantization format induces significant quantization error and leads to noticeable accuracy degradation. The accuracy deviation of MXFP4 is mainly due to the limited dynamic range and reduced representation capacity of the MXFP4 data format. we exclude MXFP4 from our primary quantitative comparisons due to its substantial error-free accuracy degradation, while retaining it in selected analyses to illustrate the effect of bounded numerical representations.

Particularly, for the image classification task, transformer-based architectures (Swin, ViT Base, and ViT Large) exhibit average accuracy deviations of 5.92\%, 6.04\%, and 6.04\% under BF/FP16, FP8, and MX quantization formats, where CNN-based architectures show larger deviations of 7.52\%, 13.22\%, and 11.4\% under the same settings, respectively. For semantic segmentation, quantized models incur average mIoU deviation of 0\%, 14.48\%, and 8.09\% under BF/FP16, FP8, and MX quantization formats, respectively. For object detection, quantized models have 0.55\%, 1.69\%, and 5.49\% average accuracy deviations. For NLU tasks, quantized models under the same configurations showcase 0\%, 0.12\%, and 0.19\% average accuracy deviations. Moreover, for MMLU tasks, the quantized LLMs under BF/FP16, FP8, and MX formats indicate 6.43\%, 8.31\%, and 9.57\% average accuracy deviations. Overall, our experimental results reveal that, compared with conventional FP8 quantization, MX quantization formats demonstrate similar-level accuracy deviations across variant DNN models, validating their efficacy for direct-cast inference.

\begin{figure*}[!t]
\centering
\subfloat[Image classification]{\includegraphics[width=0.33\textwidth]{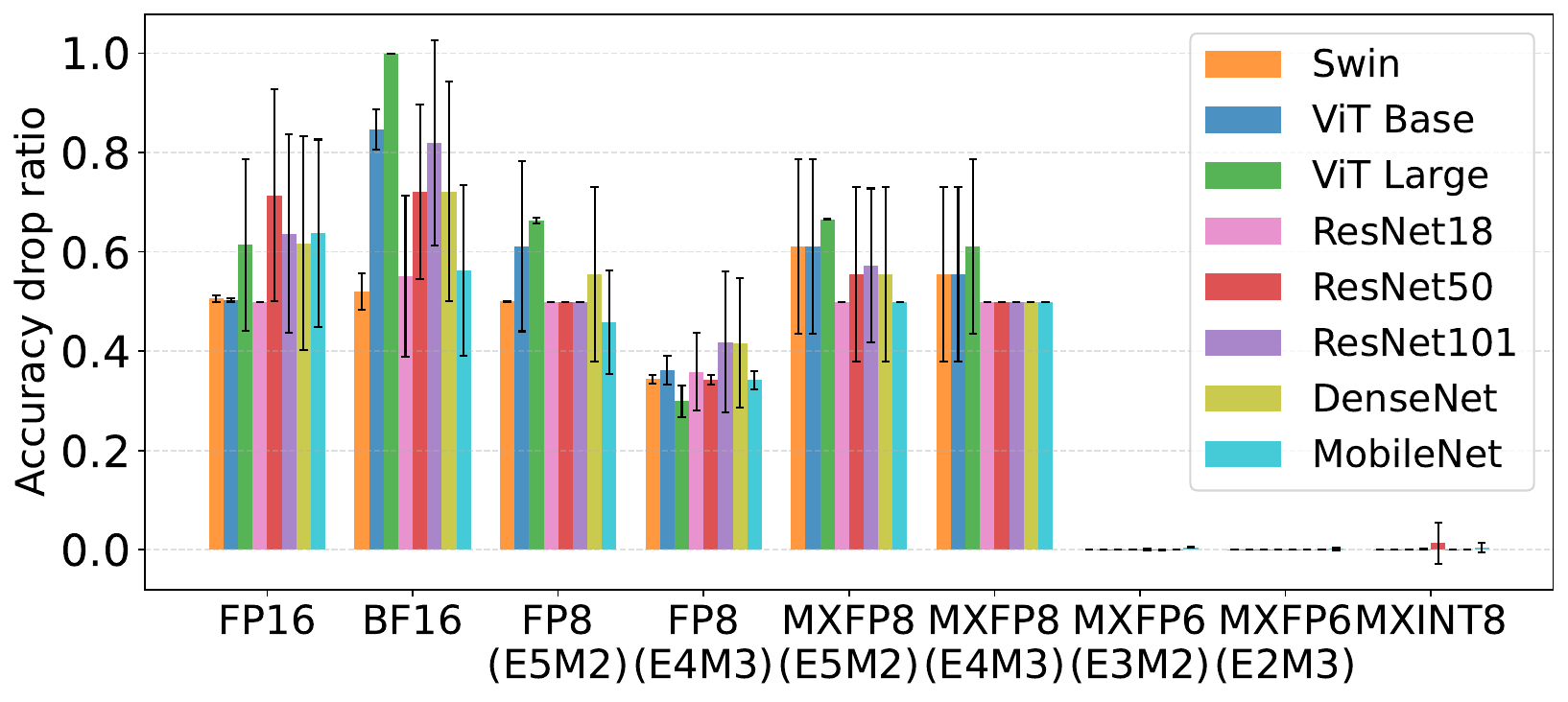}\label{fig:cv_baseline}}
\hfil
\subfloat[Semantic segmentation]{\includegraphics[width=0.33\textwidth]{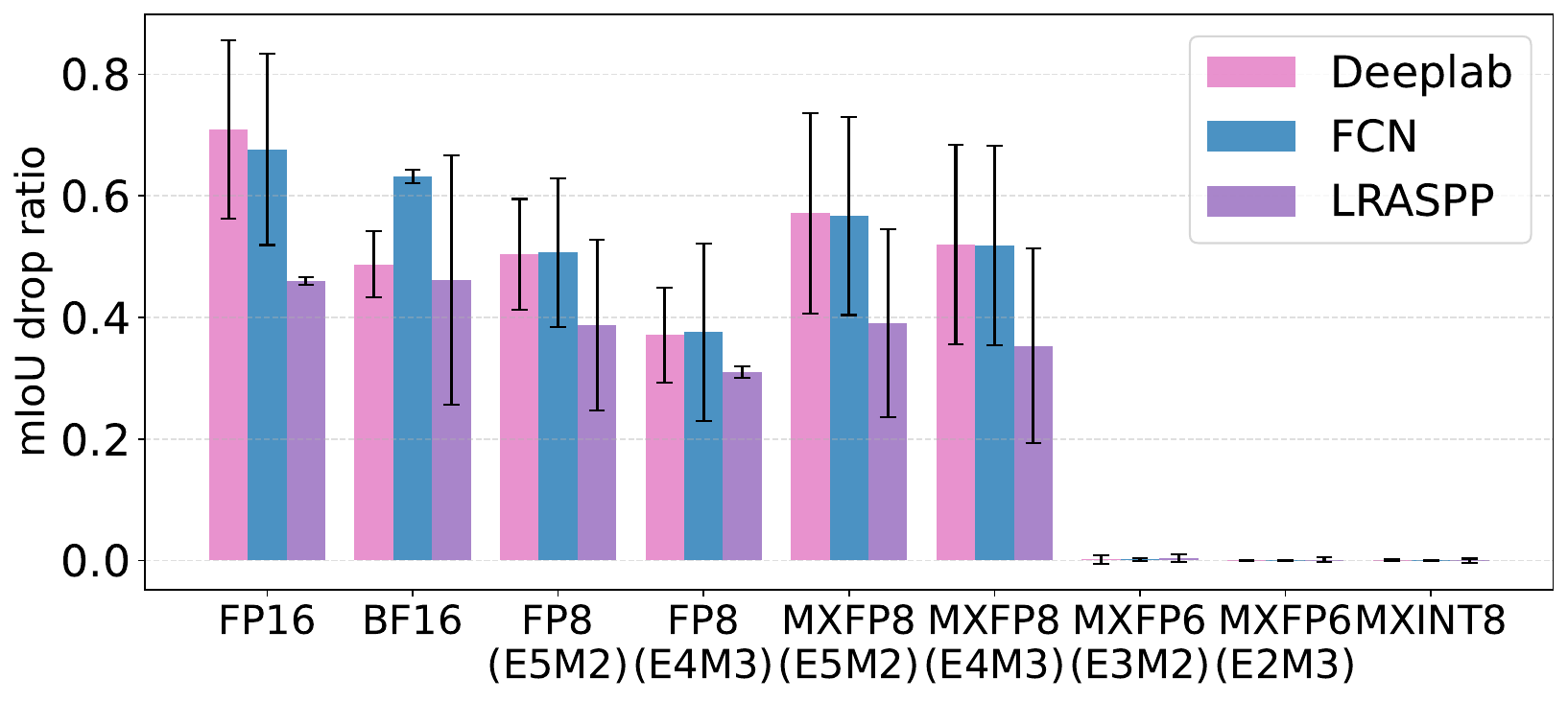}\label{fig:ss_baseline}}
\hfil
\subfloat[Object detection]{\includegraphics[width=0.33\textwidth]{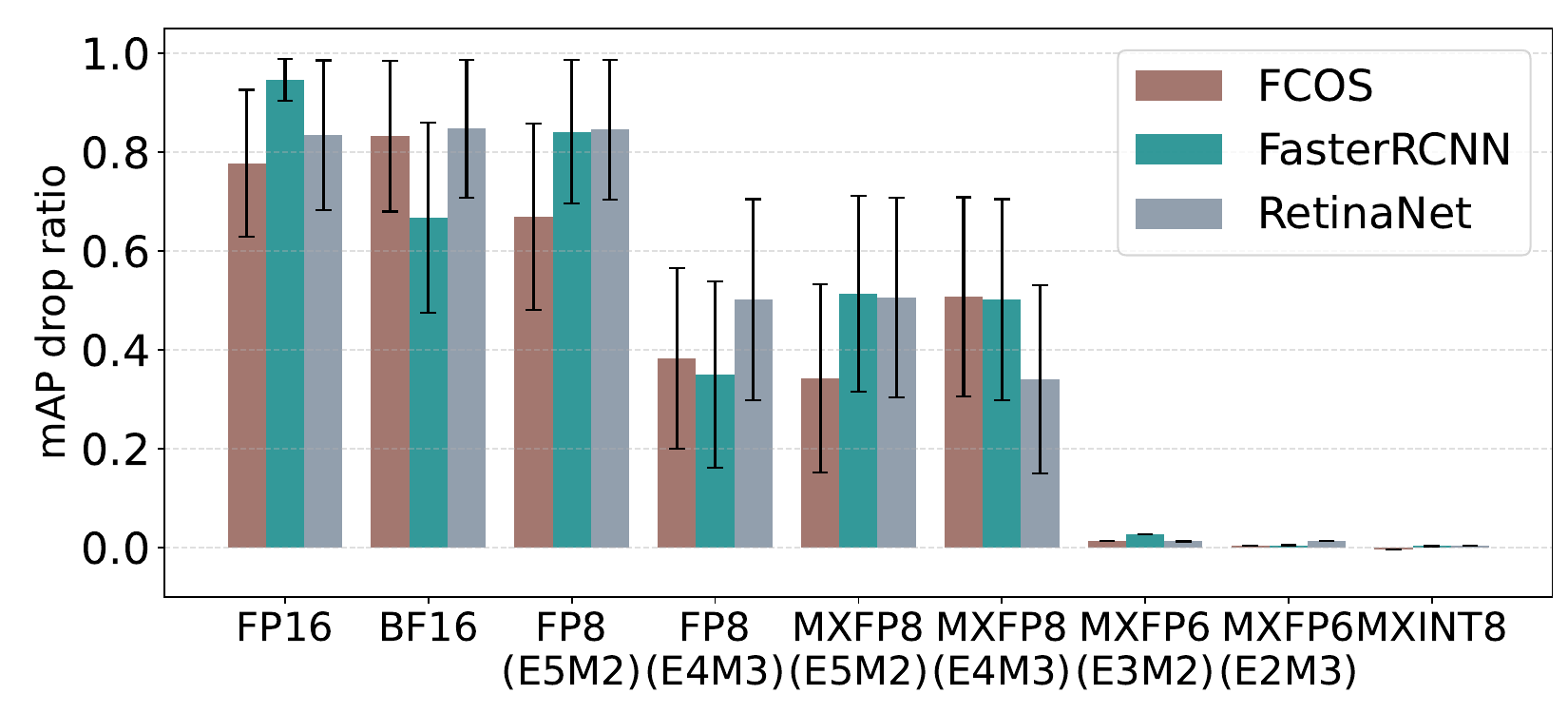}\label{fig:obj_baseline}}\\
\subfloat[NLU - SST2]{\includegraphics[width=0.33\textwidth]{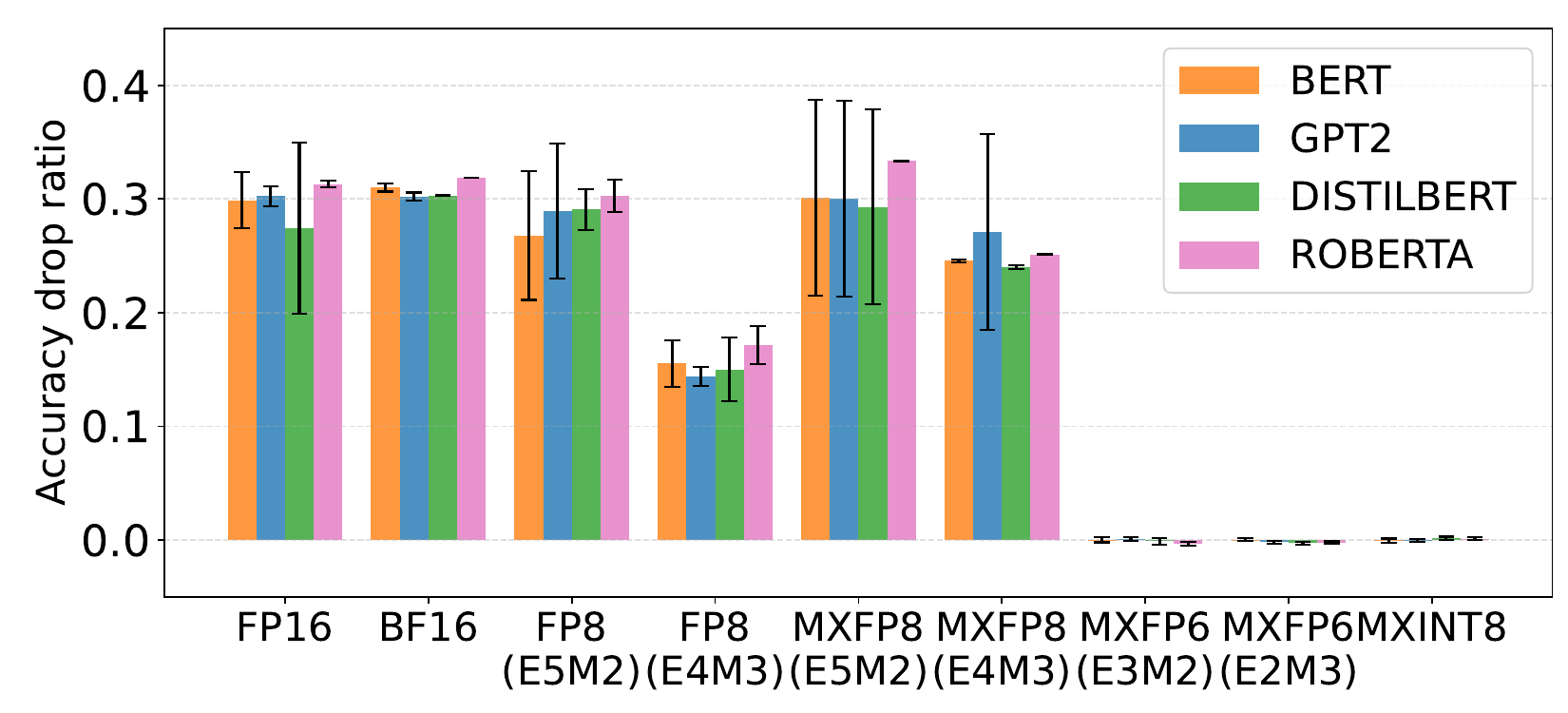}\label{fig:nlp_baseline1}}
\hfil
\subfloat[NLU - QNLI]{\includegraphics[width=0.33\textwidth]{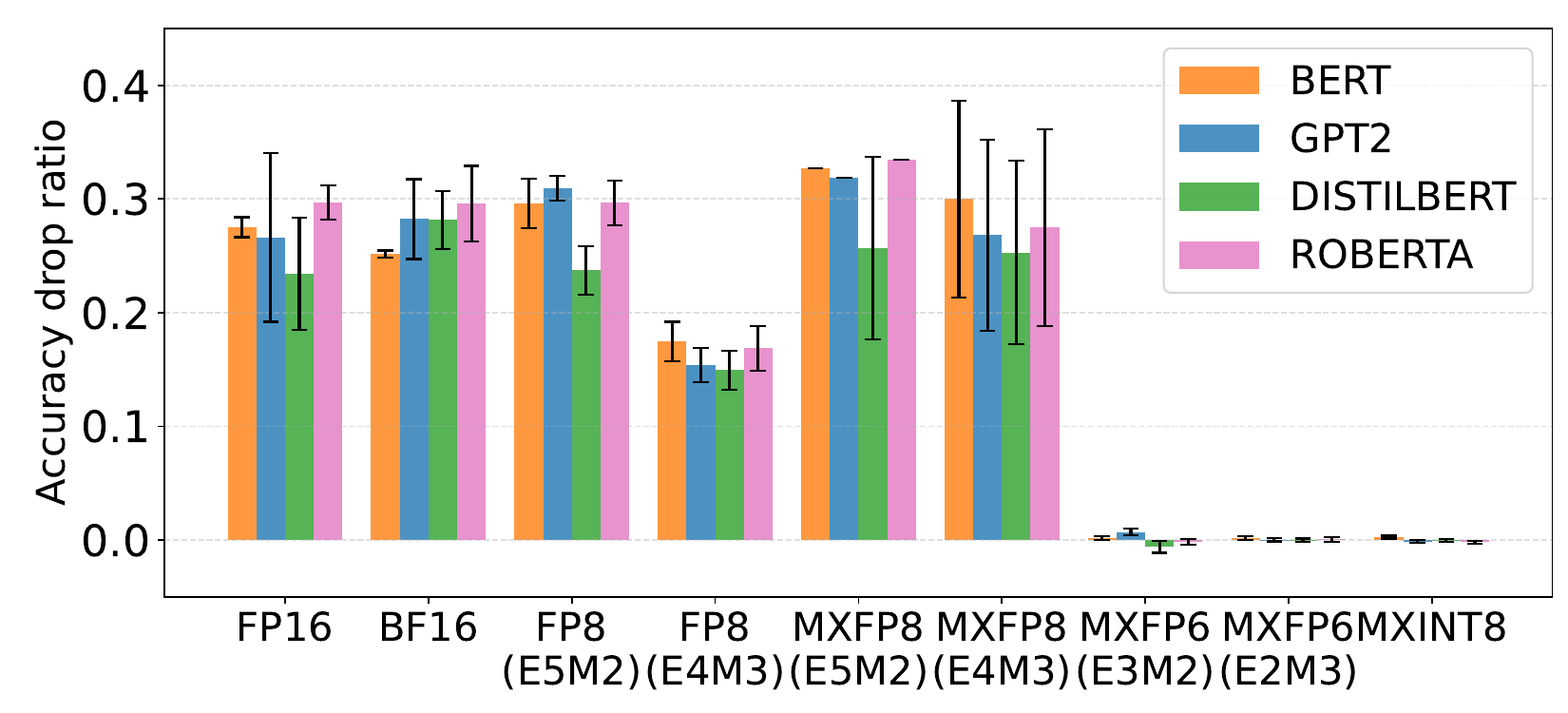}\label{fig:nlp_baseline2}}
\hfil
\subfloat[Generative AI - MMLU]{\includegraphics[width=0.33\textwidth]{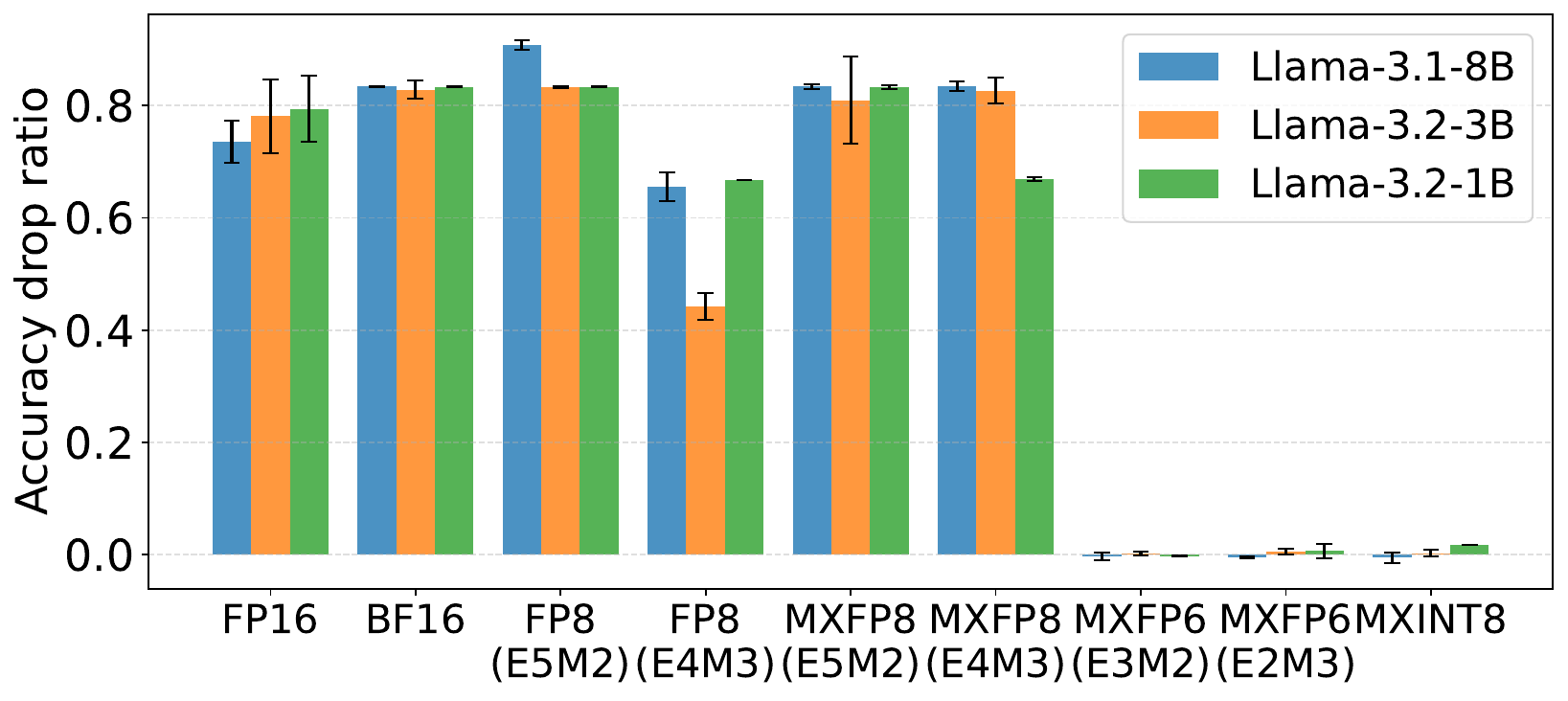}\label{fig:llm_baseline}}
\caption{Averaged accuracy drop ratio of diverse DNN models across different
quantization formats.}
\label{fig:res}
\end{figure*}

\subsection{Format-wise Error Resilience Evaluation}
\noindent\textbf{Observation 2:  MX quantization formats provide substantially stronger soft error resilience than conventional BF/FP16 and FP8 quantization formats, with MXFP6 and MXINT8 exhibiting high robustness against soft errors.}

The error resilience evaluations of different quantized DNN models are
illustrated in Fig.~\ref{fig:res}. According to different DNN models and
various tasks across CV, NLP and LLM application domains, the MX quantization
format, especially the MXFP6(E2M3), MXFP6(E3M2), and MXINT8 format, showcases
significant soft error resilience, outperforming all BF/FP16 and FP8
quantization formats.

We can observe that the error resilience has similar trends across diverse DNN
models and application domains, such as MX quantization formats $>$ FP8
quantization format $>$ BF/FP16 quantization formats. Specifically, for image
classification tasks, the DNN models quantized using BF/FP16, FP8, and MX
quantization formats have 65.44\%, 44.75\%, and 21.95\% average accuracy
drops. For semantic segmentation, the quantized DNN models in 16-bit, 8-bit
and MX formats denote 57.17\%, 41\%, and 19.47\% average mIoU drop ratios. For object detection, the quantized models in 16-bit, 8-bit
and MX formats denote 81.75\%, 59.81\%, and 18.55\% average mAP drop ratios.
For language models, the BF/FP16, FP8, and MX quantization formats have
average accuracy drop ratios of 28.63\%, 22.13\%, and 11.35\%, respectively.
For LLMs, three formats have 80.01\%, 72.3\% and 32.2\% average accuracy
drops. It is worth mentioning that the MXFP6 and MXINT8 have a near-zero
accuracy drop ratio across all different DNN models and benchmarks.

Based on our observations, the strong resilience of MXFP6 and MXINT8 is closely related to their bounded numerical ranges. Compared with MXFP8, these formats substantially constrain the magnitude of corrupted values and avoid extreme numerical deviations caused by bit flips.

\begin{figure*}[!t]
\centering

\subfloat[Swin]{\includegraphics[width=0.24\textwidth]{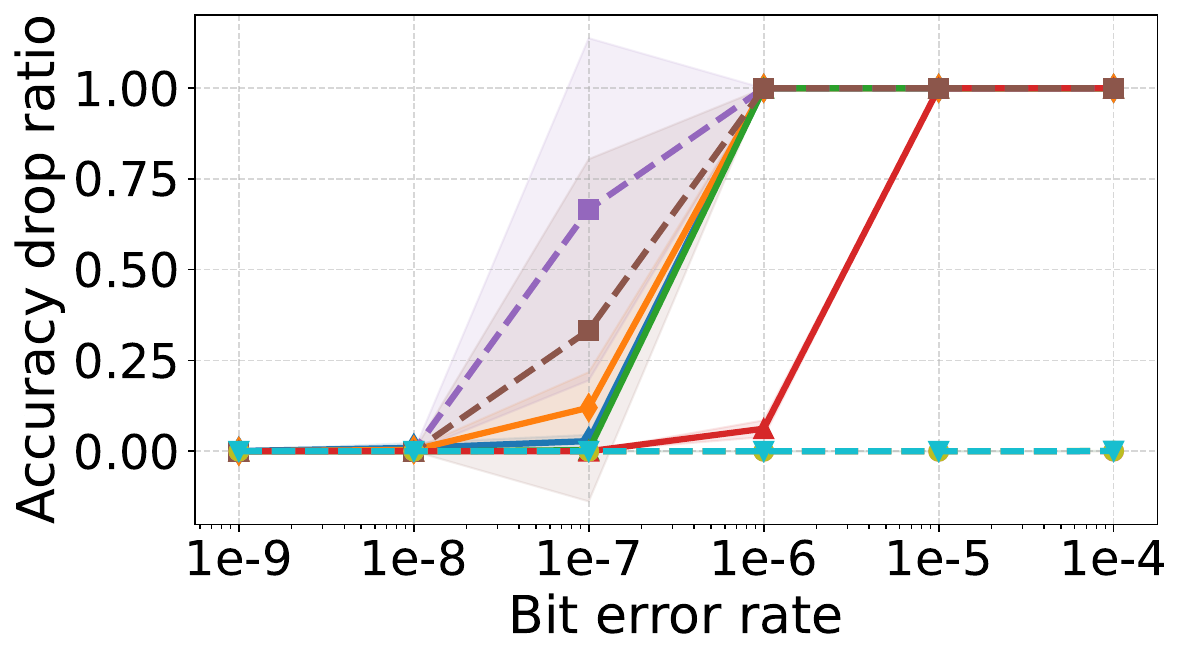}\label{fig:swin}}
\subfloat[ViT Base]{\includegraphics[width=0.24\textwidth]{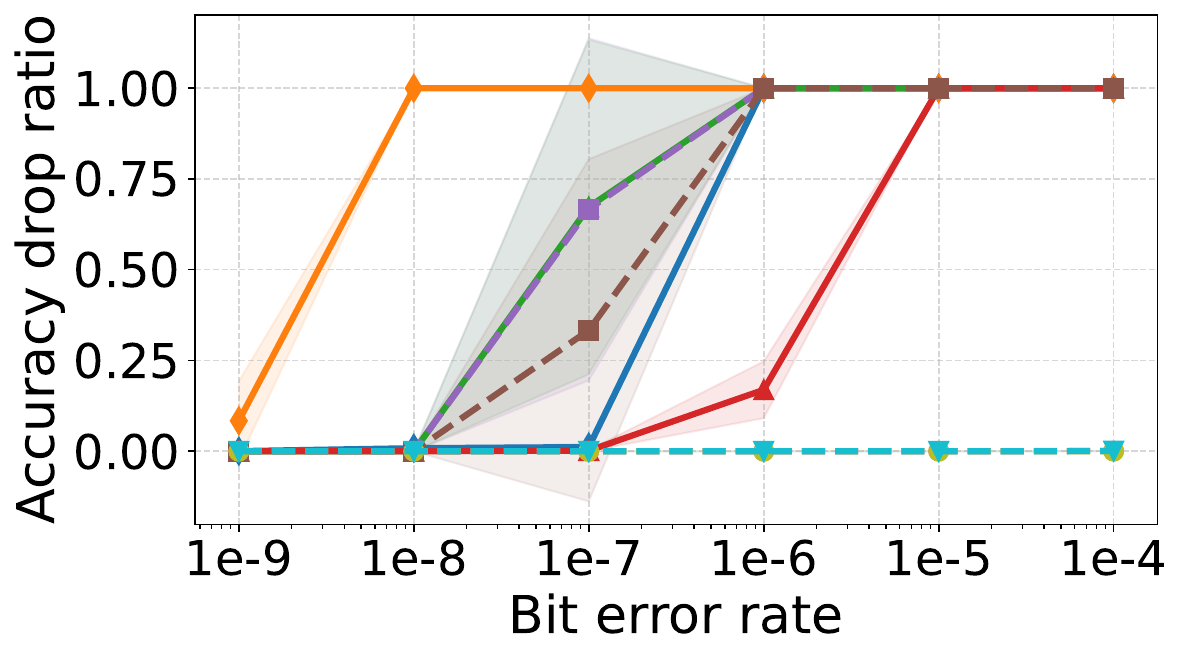}\label{fig:vit_b}}
\subfloat[ViT Large]{\includegraphics[width=0.24\textwidth]{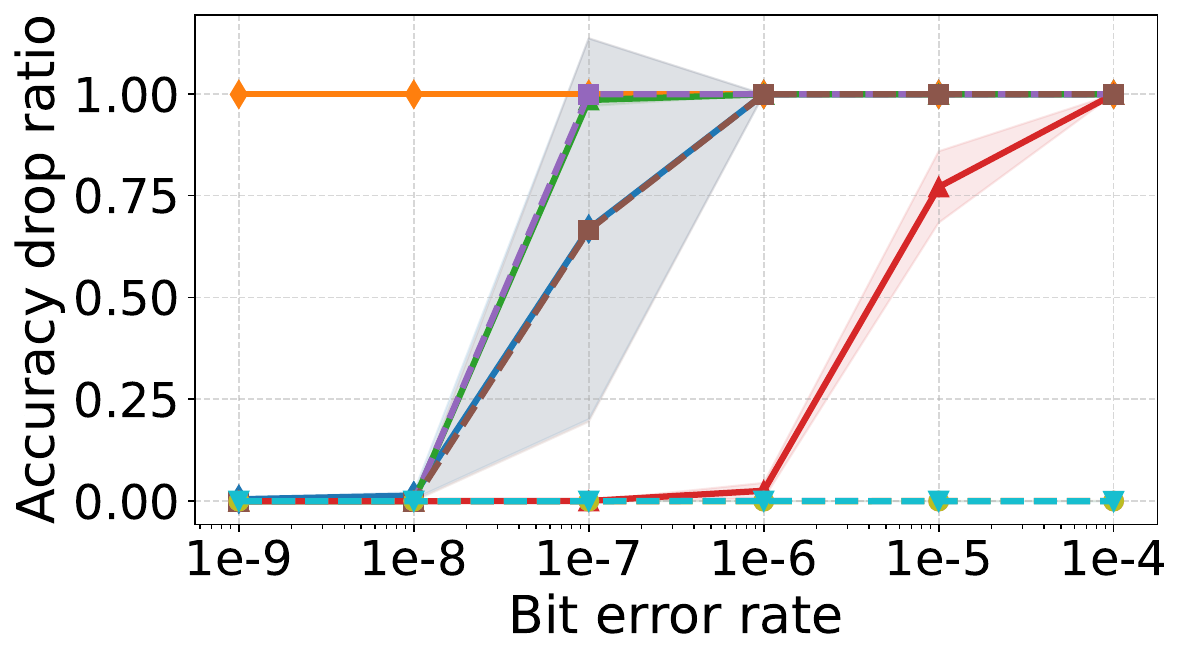}\label{fig:vit_l}}
\subfloat[DenseNet]{\includegraphics[width=0.24\textwidth]{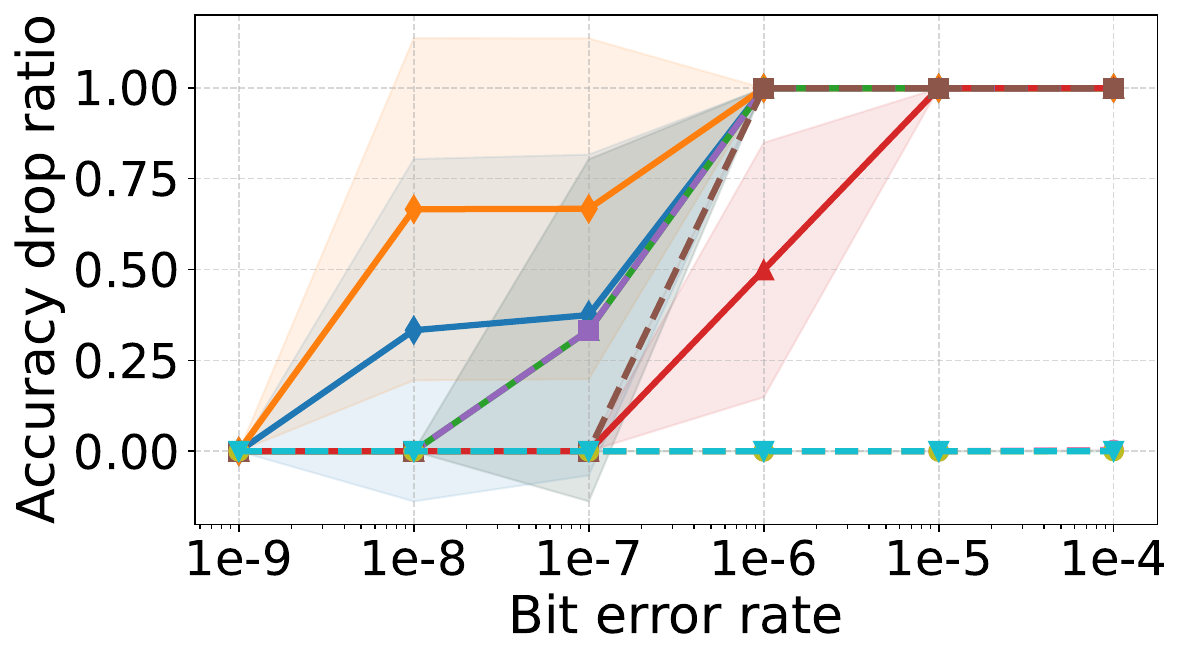}\label{fig:densenet}}\\[-1mm]

\subfloat[ResNet18]{\includegraphics[width=0.24\textwidth]{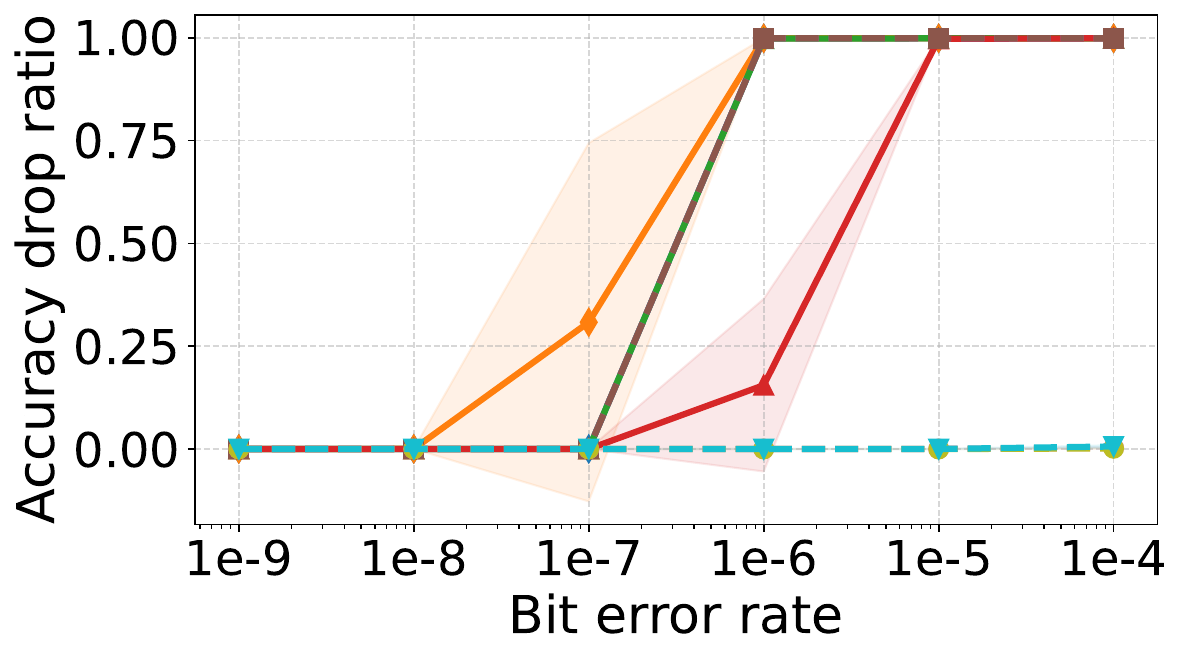}\label{fig:resnet18}}
\subfloat[ResNet50]{\includegraphics[width=0.24\textwidth]{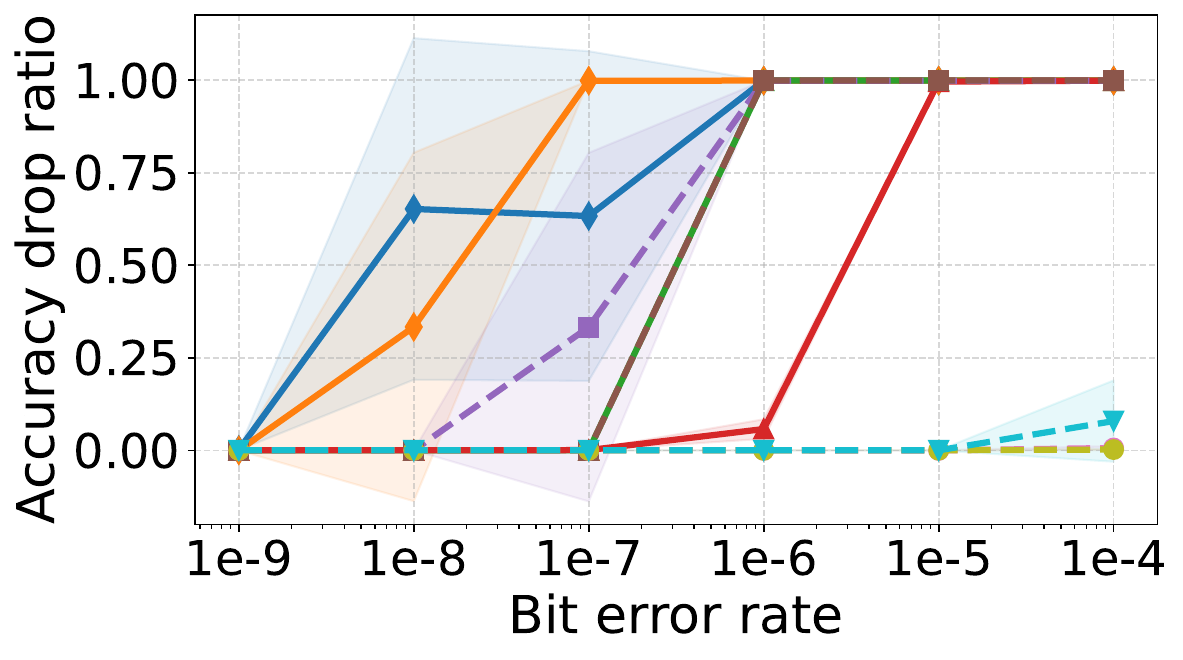}\label{fig:resnet50}}
\subfloat[ResNet101]{\includegraphics[width=0.24\textwidth]{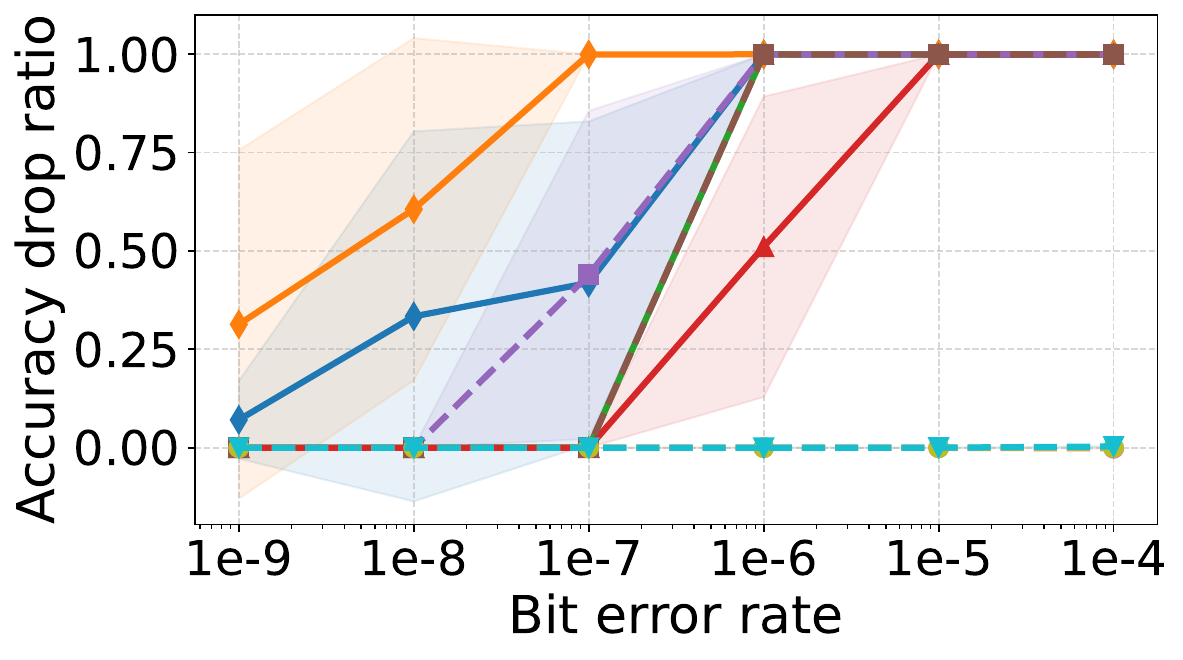}\label{fig:resnet101}}
\subfloat[MobileNet]{\includegraphics[width=0.24\textwidth]{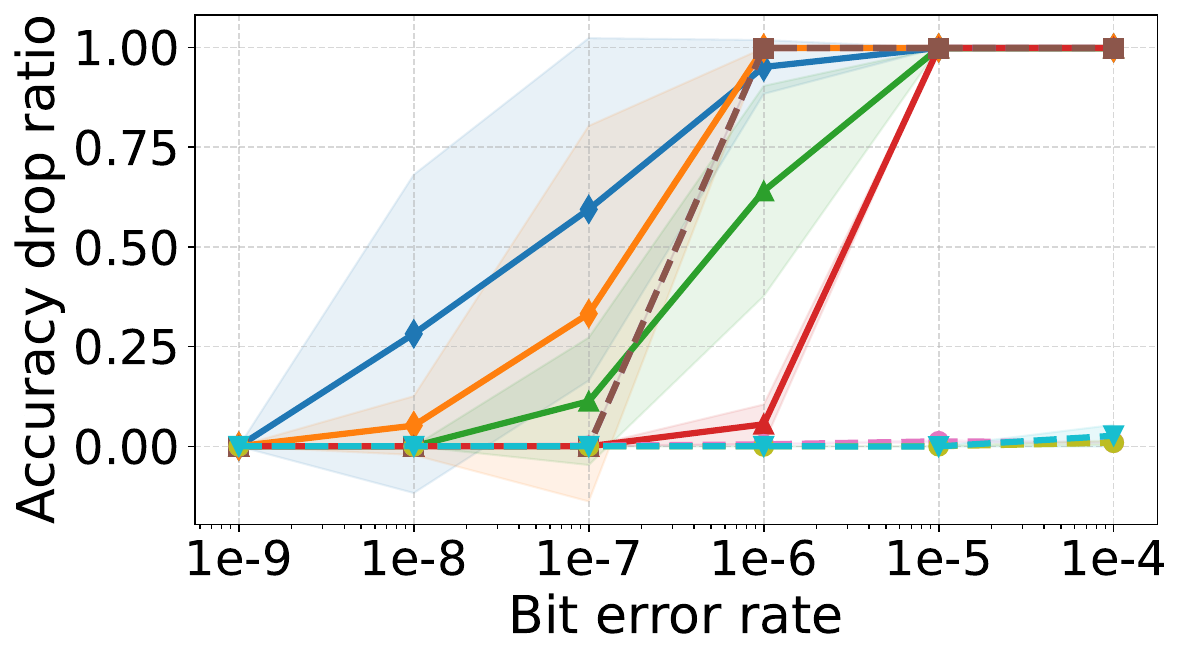}\label{fig:mobilenet}}\\[-1mm]

\subfloat[DeepLabV3]{\includegraphics[width=0.24\textwidth]{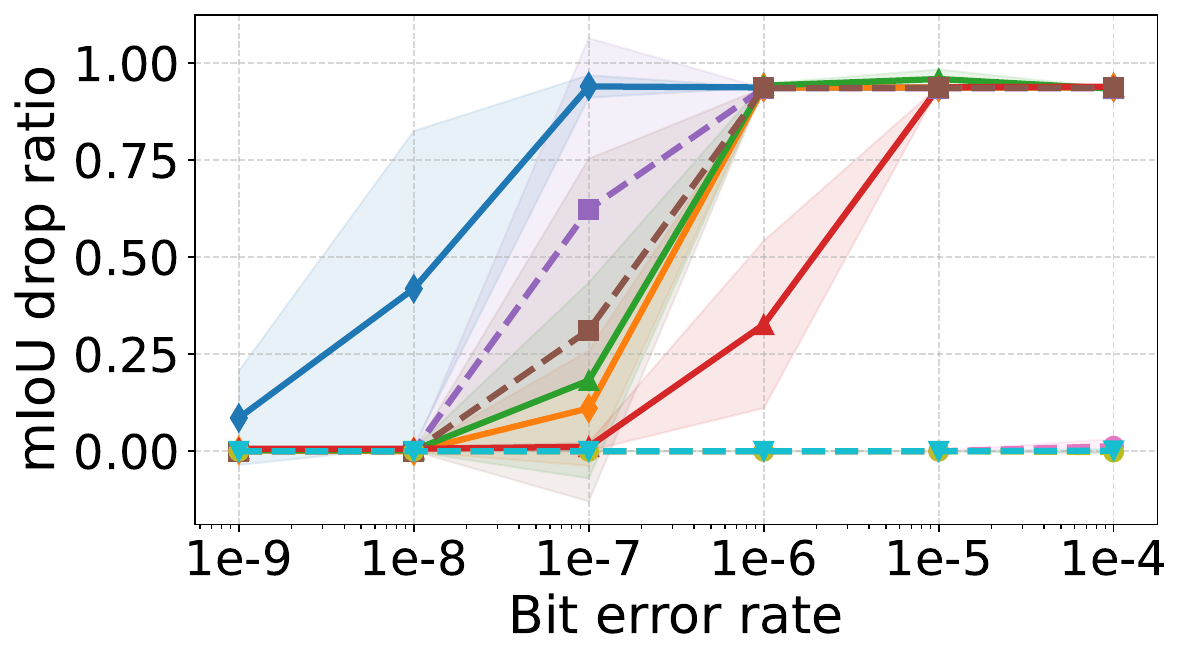}\label{fig:deeplab}}
\subfloat[FCN]{\includegraphics[width=0.24\textwidth]{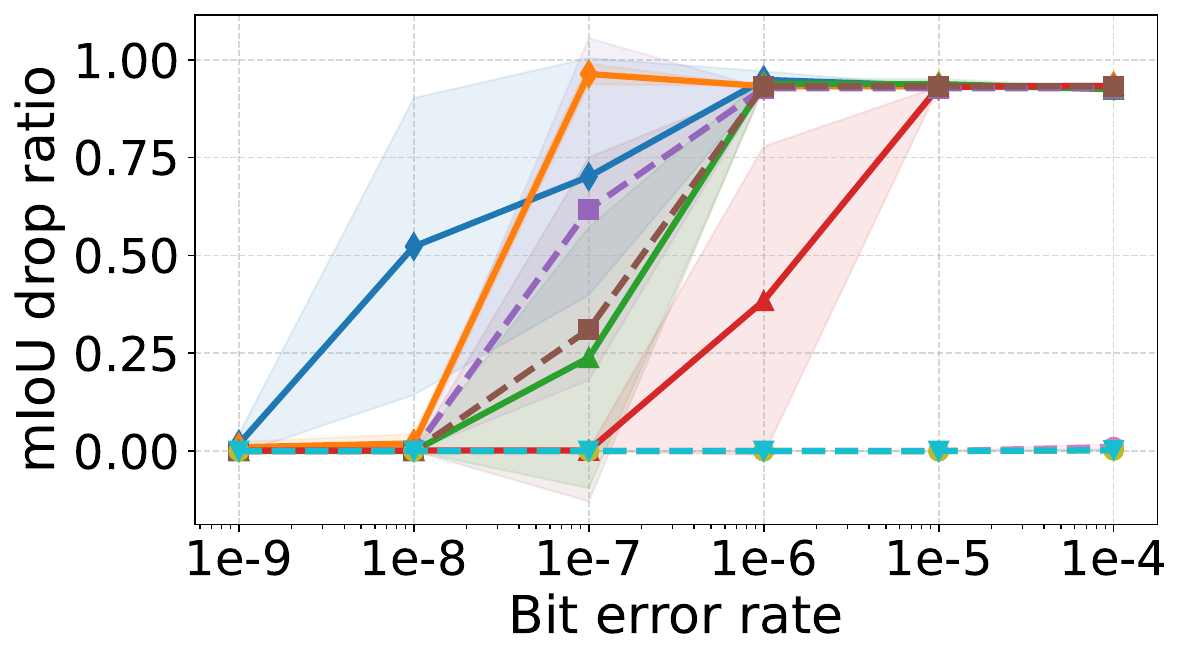}\label{fig:fcn}}
\subfloat[LRASPP]{\includegraphics[width=0.24\textwidth]{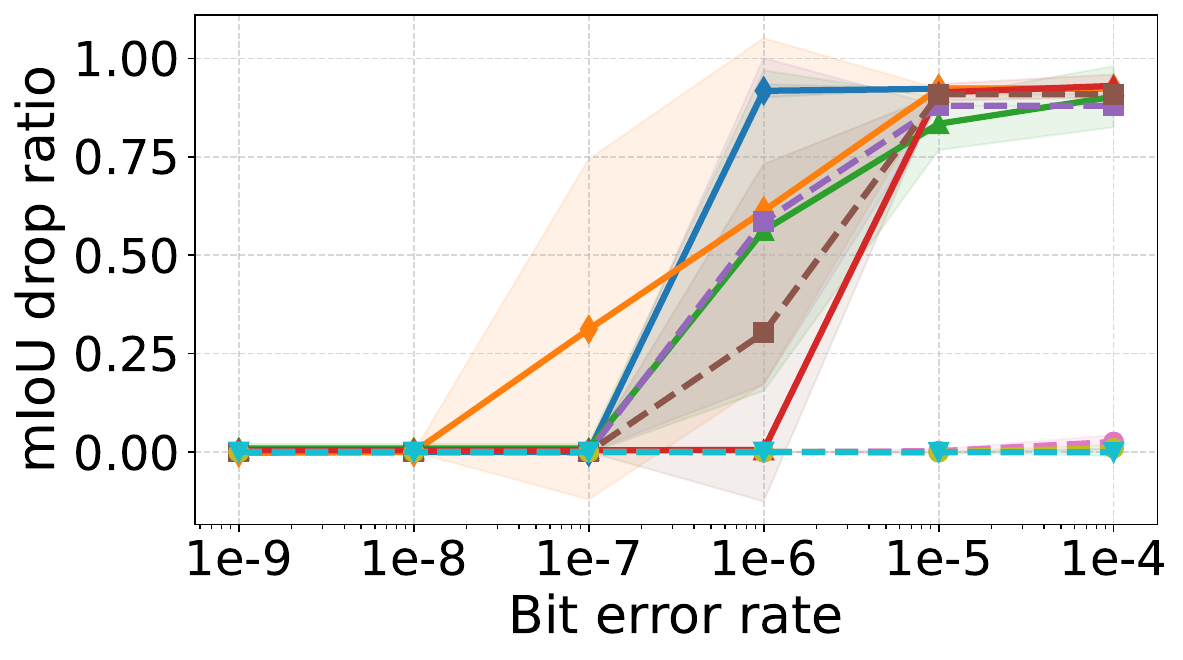}\label{fig:lraspp}}\\[-1mm]

\subfloat[FCOS]{\includegraphics[width=0.24\textwidth]{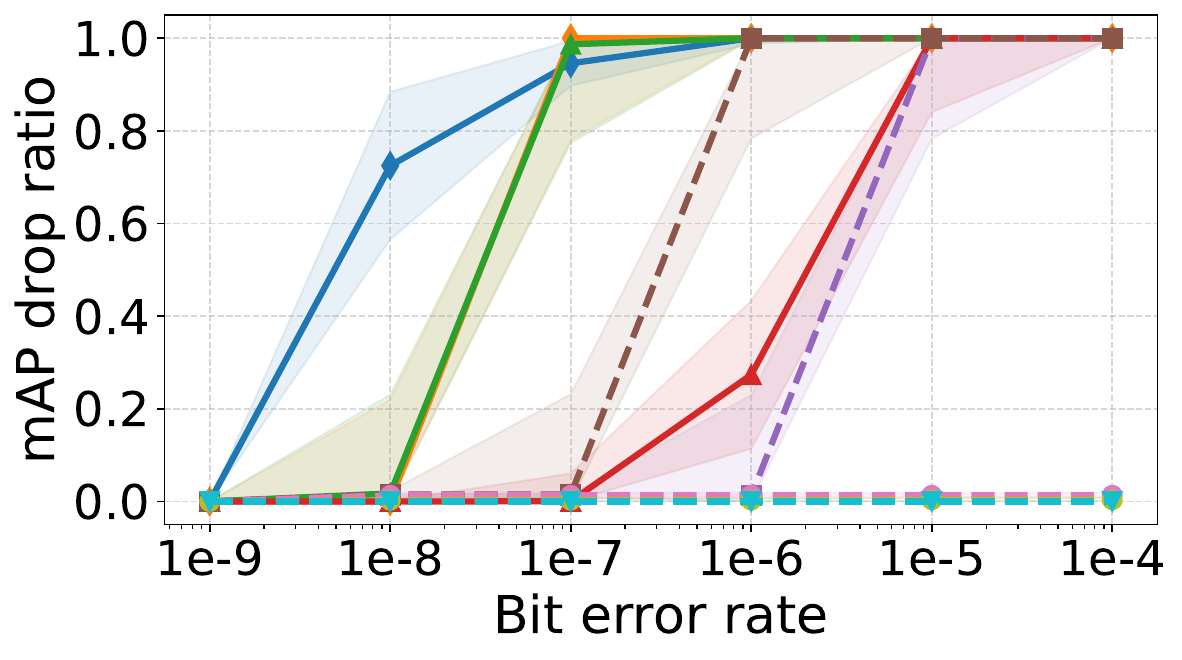}\label{fig:fcos}}
\subfloat[Faster R-CNN]{\includegraphics[width=0.24\textwidth]{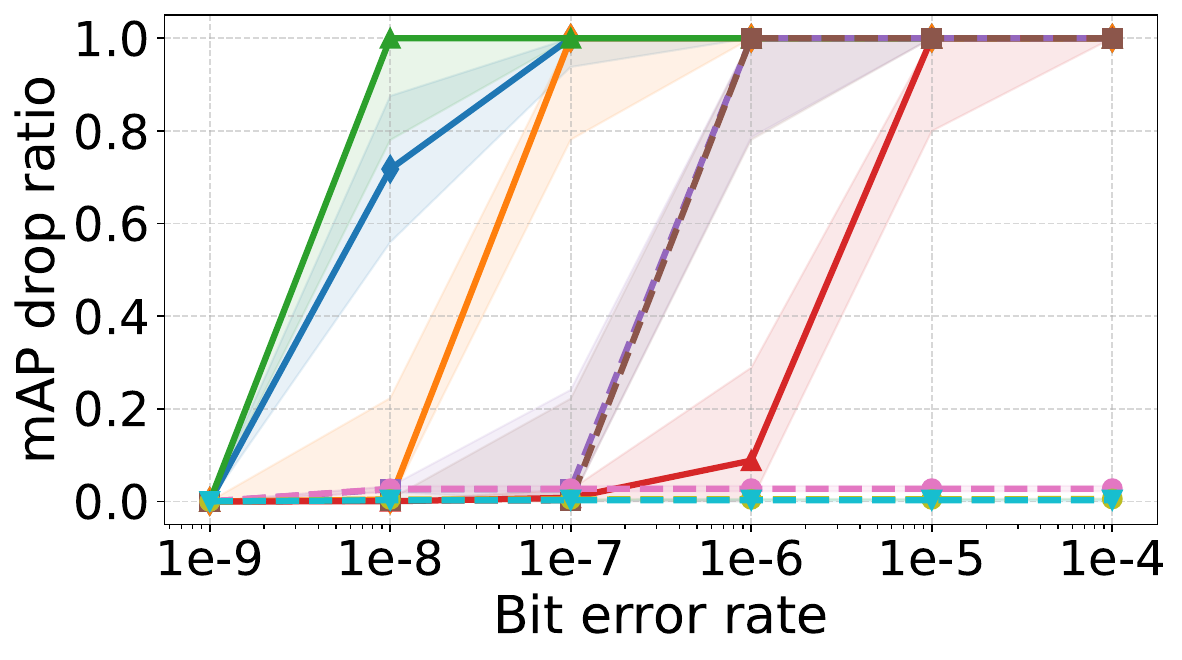}\label{fig:fasterrcnn}}
\subfloat[RetinaNet]{\includegraphics[width=0.24\textwidth]{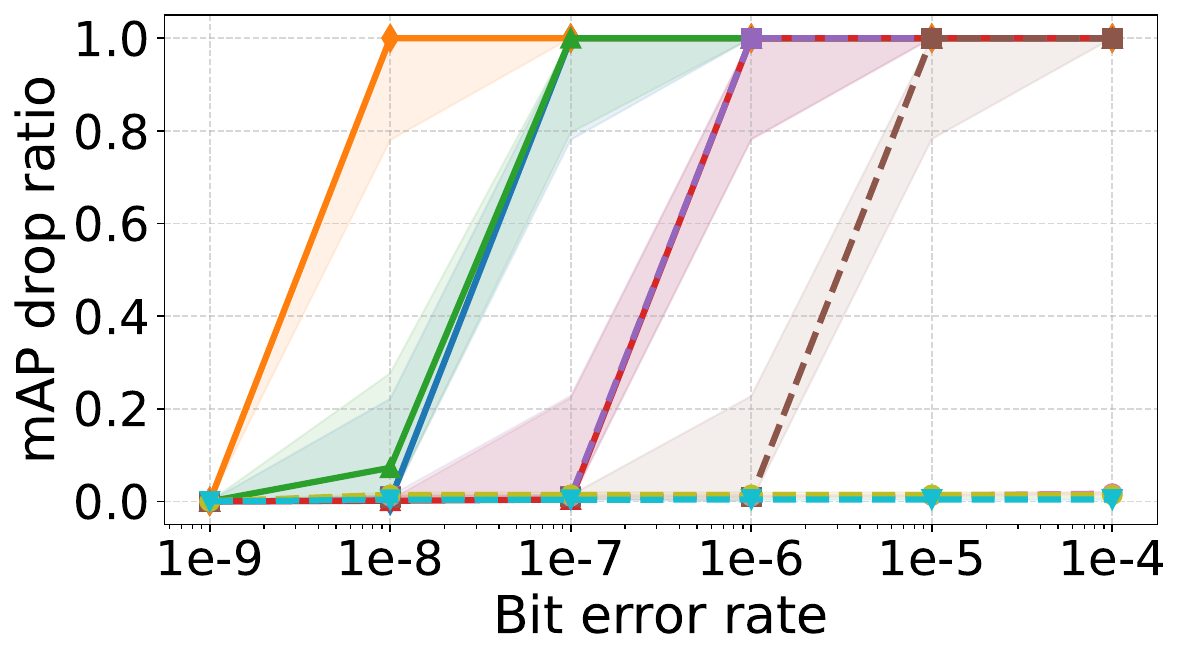}\label{fig:retinanet}}

\includegraphics[width=0.78\textwidth]{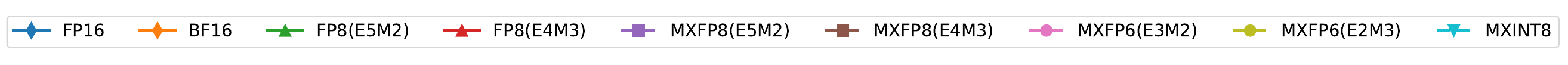}

\caption{Model-wise soft-error resilience evaluation across vision models for
image classification, semantic segmentation, and object detection under bit
error rates ranging from $10^{-9}$ to $10^{-4}$.}
\label{fig:modelwise_vision}
\end{figure*}

\begin{figure*}[!t]
\centering

\subfloat[BERT SST-2]{\includegraphics[width=0.24\textwidth]{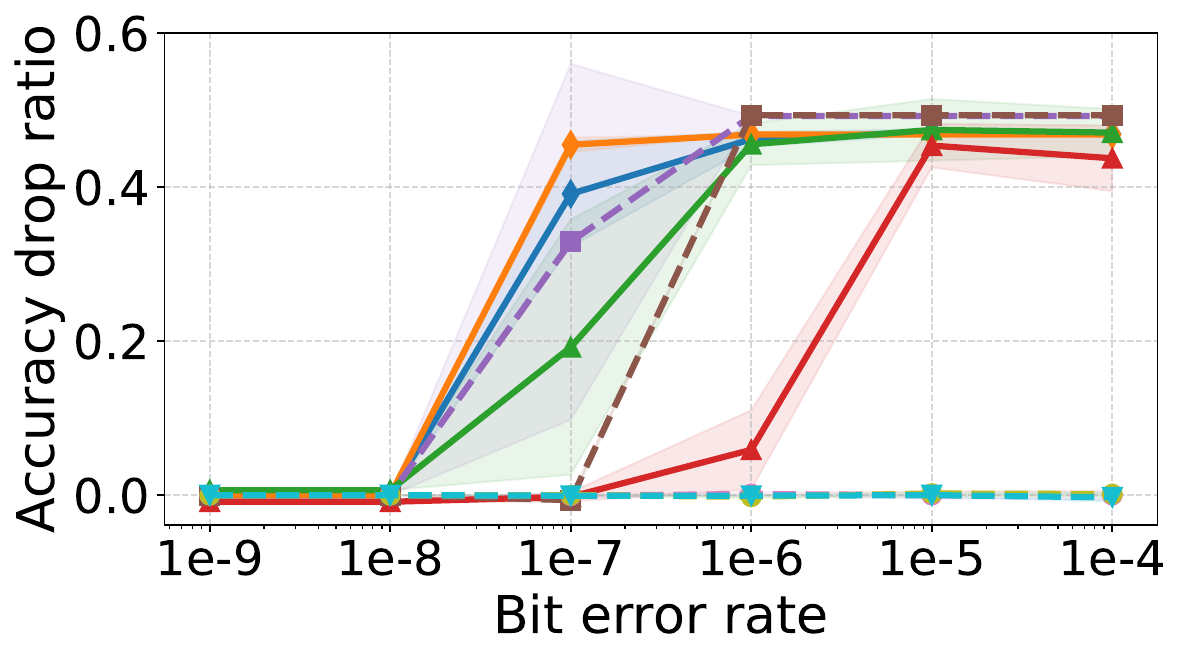}\label{fig:bert_sst2}}
\subfloat[BERT QNLI]{\includegraphics[width=0.24\textwidth]{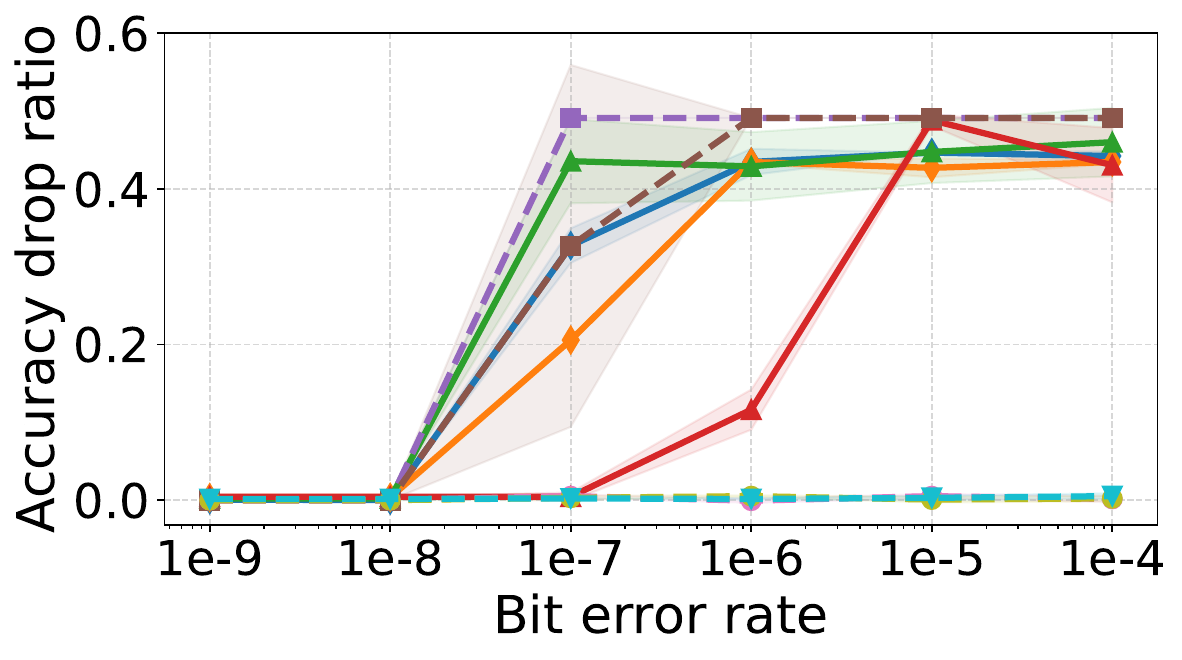}\label{fig:bert_qnli}}
\subfloat[GPT-2 SST-2]{\includegraphics[width=0.24\textwidth]{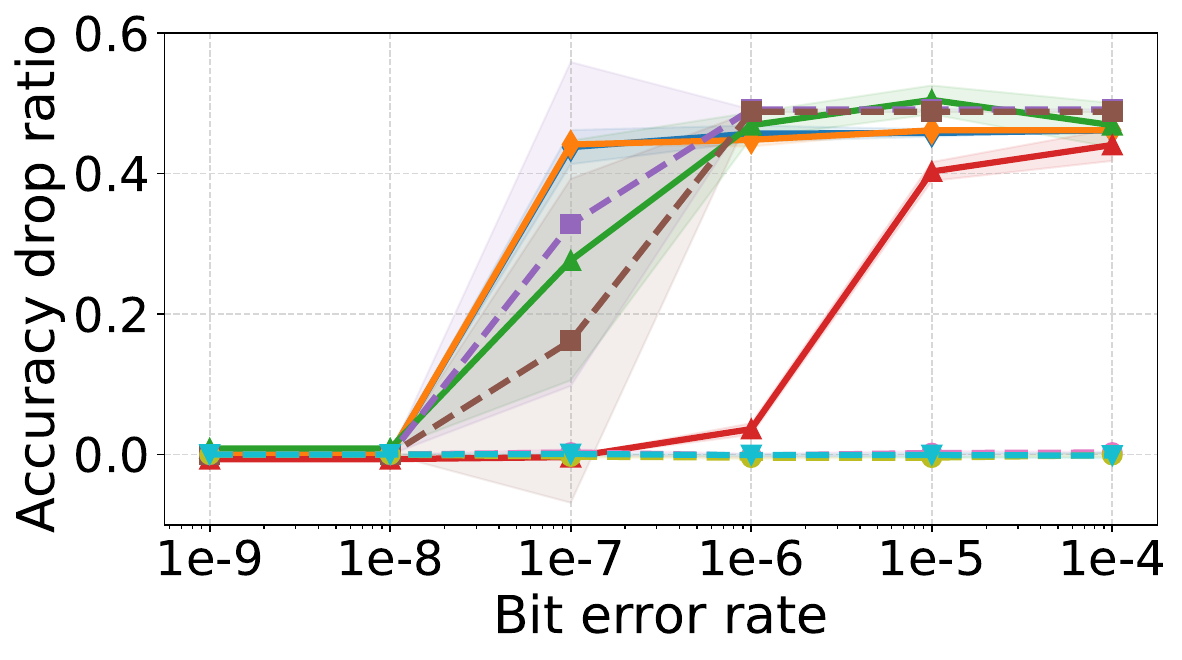}\label{fig:GPT-2_sst2}}
\subfloat[GPT-2 QNLI]{\includegraphics[width=0.24\textwidth]{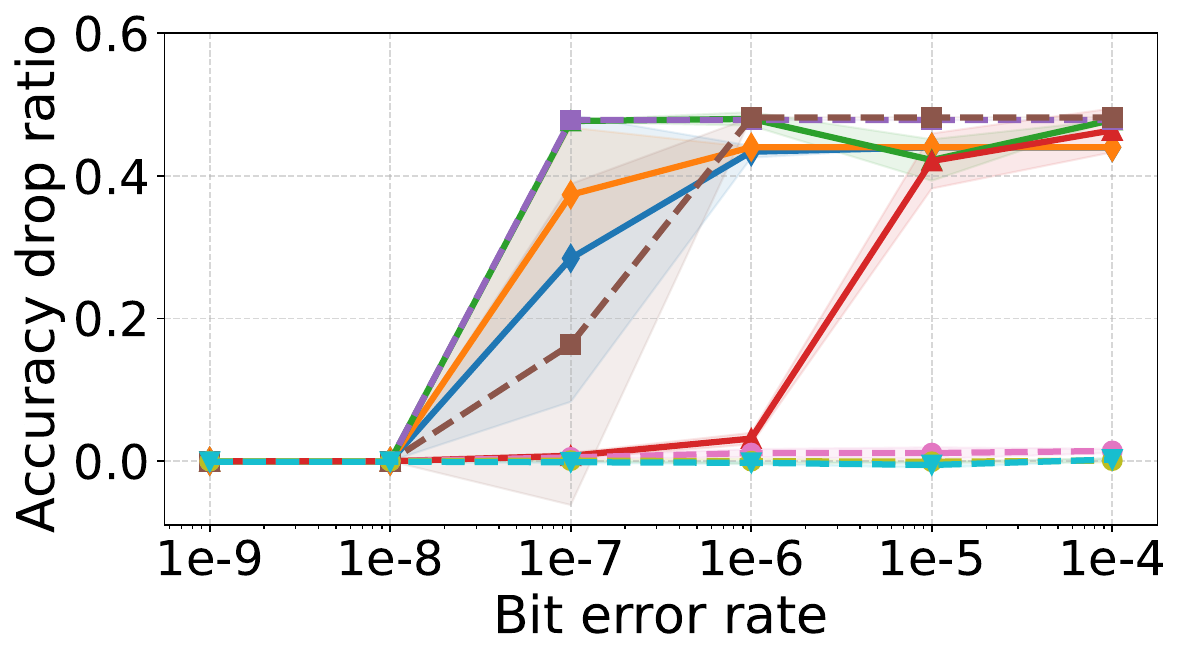}\label{fig:GPT-2_qnli}}\\[-1mm]

\subfloat[DistilBERT SST-2]{\includegraphics[width=0.24\textwidth]{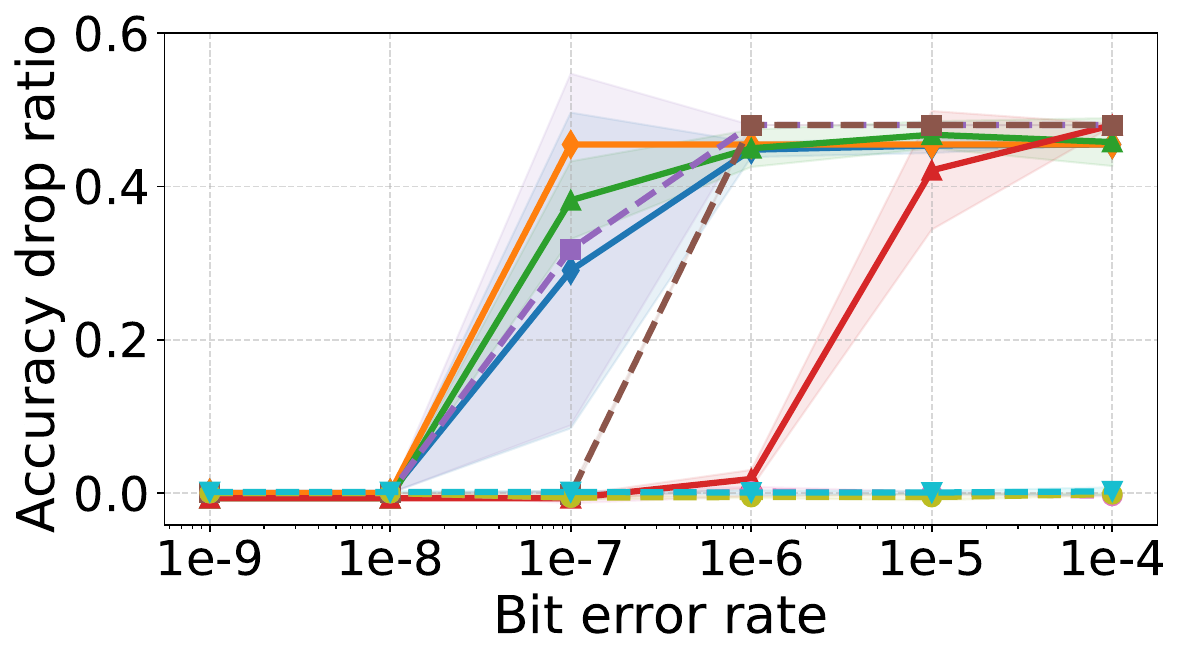}\label{fig:distil_sst2}}
\subfloat[DistilBERT QNLI]{\includegraphics[width=0.24\textwidth]{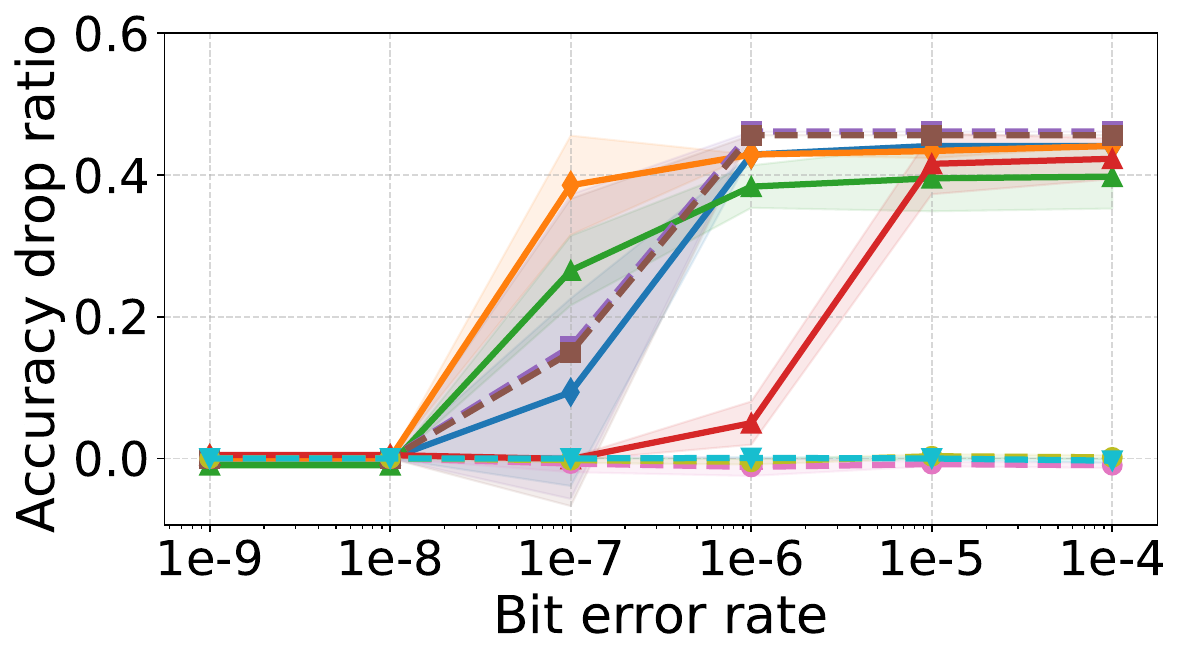}\label{fig:distil_qnli}}
\subfloat[RoBERTa SST-2]{\includegraphics[width=0.24\textwidth]{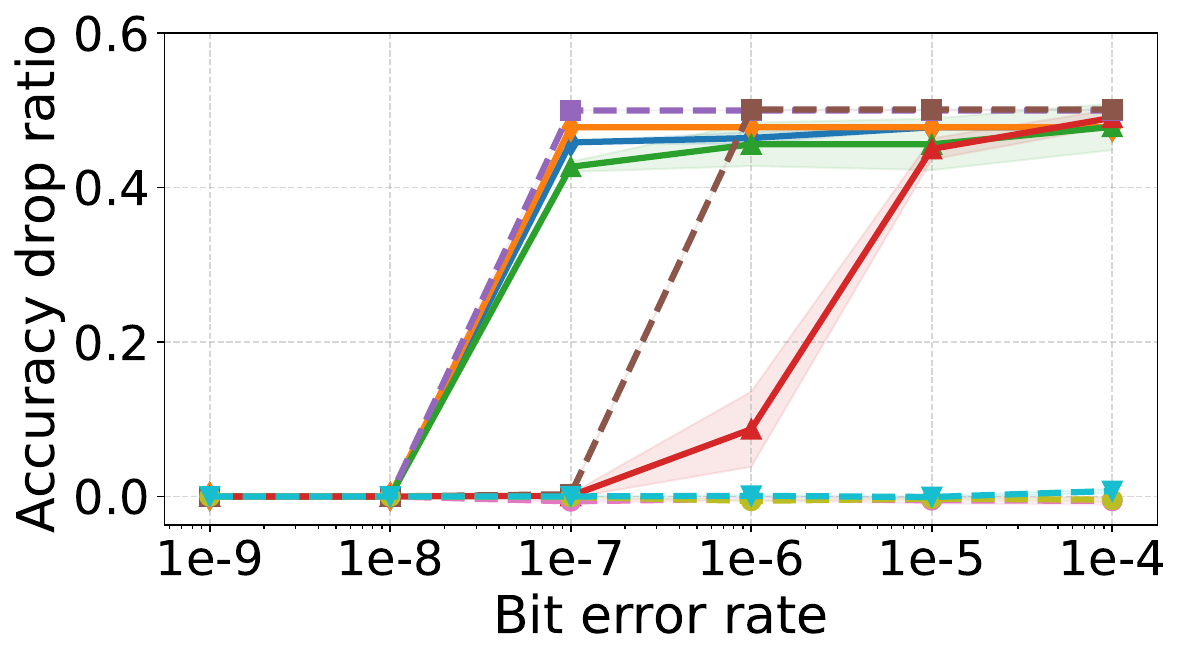}\label{fig:roberta_sst2}}
\subfloat[RoBERTa QNLI]{\includegraphics[width=0.24\textwidth]{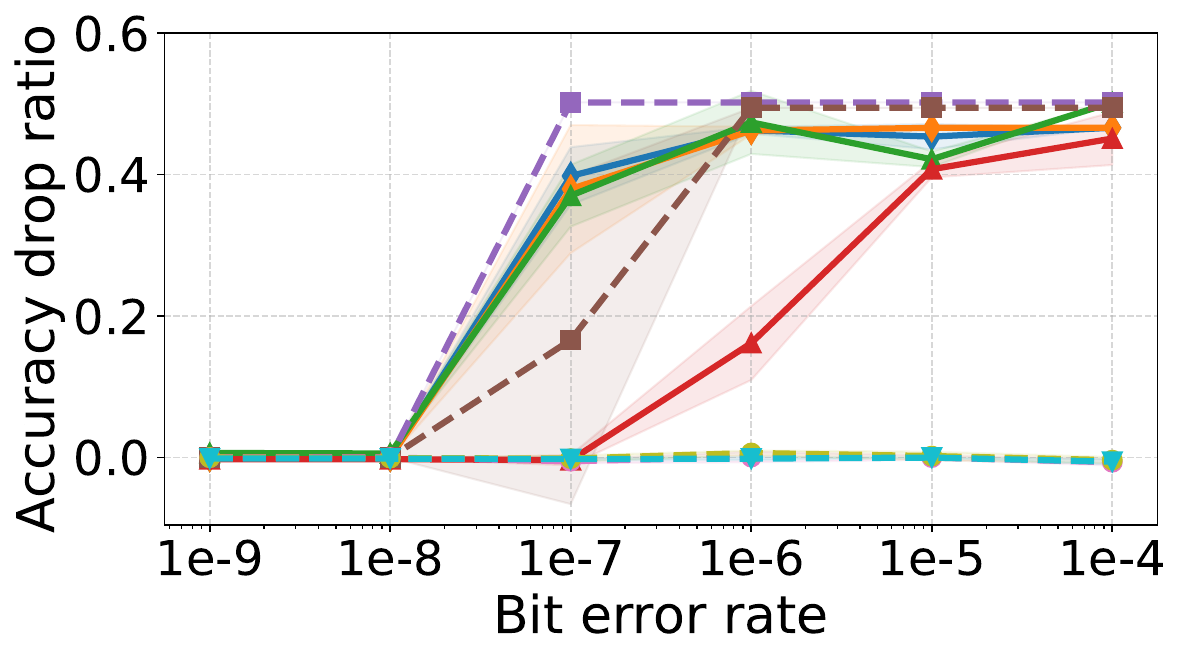}\label{fig:roberta_qnli}}\\[-1mm]

\subfloat[LLaMA-3.1-8B]{\includegraphics[width=0.24\textwidth]{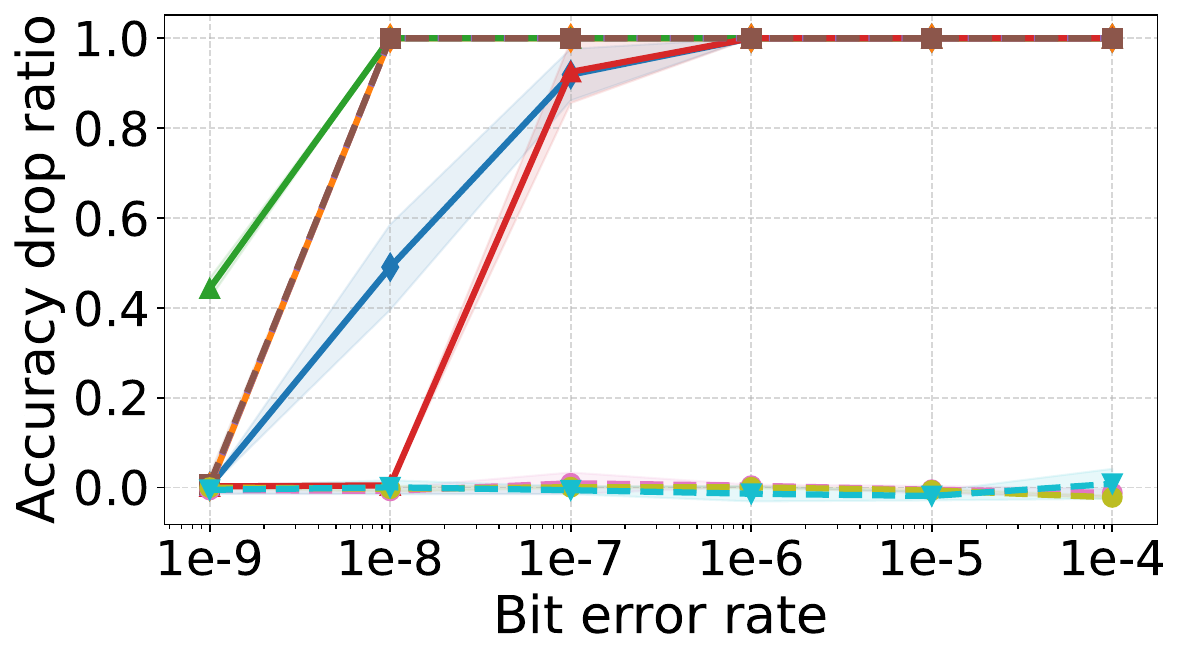}\label{fig:LLaMA8}}
\subfloat[LLaMA-3.2-3B]{\includegraphics[width=0.24\textwidth]{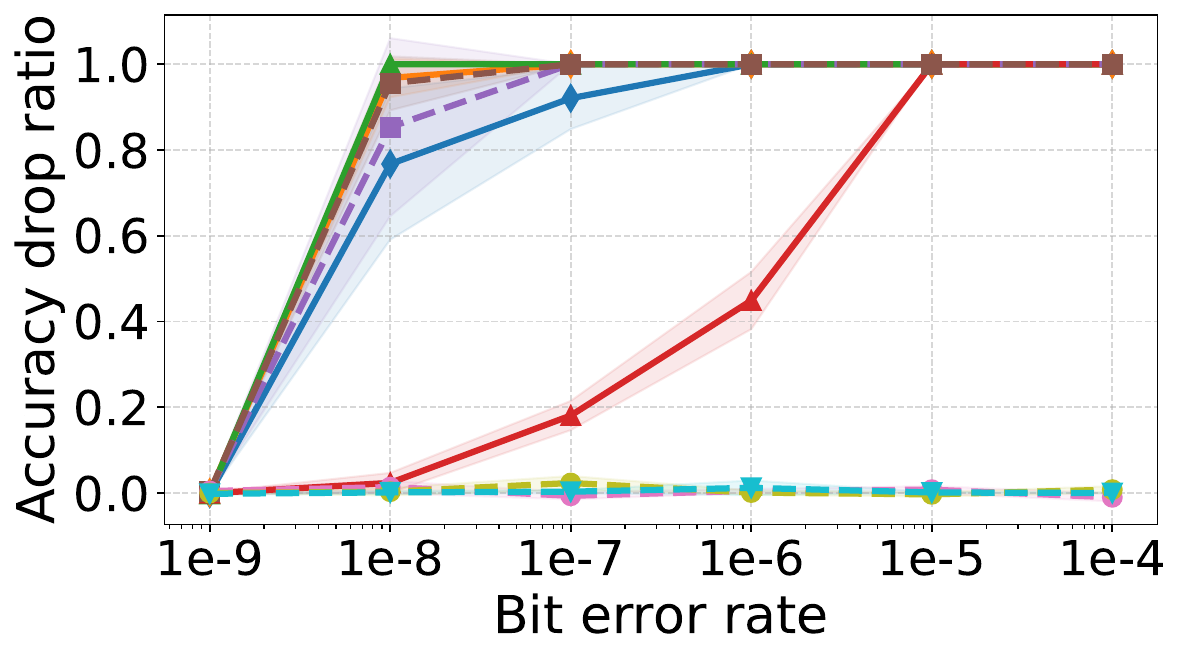}\label{fig:LLaMA3}}
\subfloat[LLaMA-3.2-1B]{\includegraphics[width=0.24\textwidth]{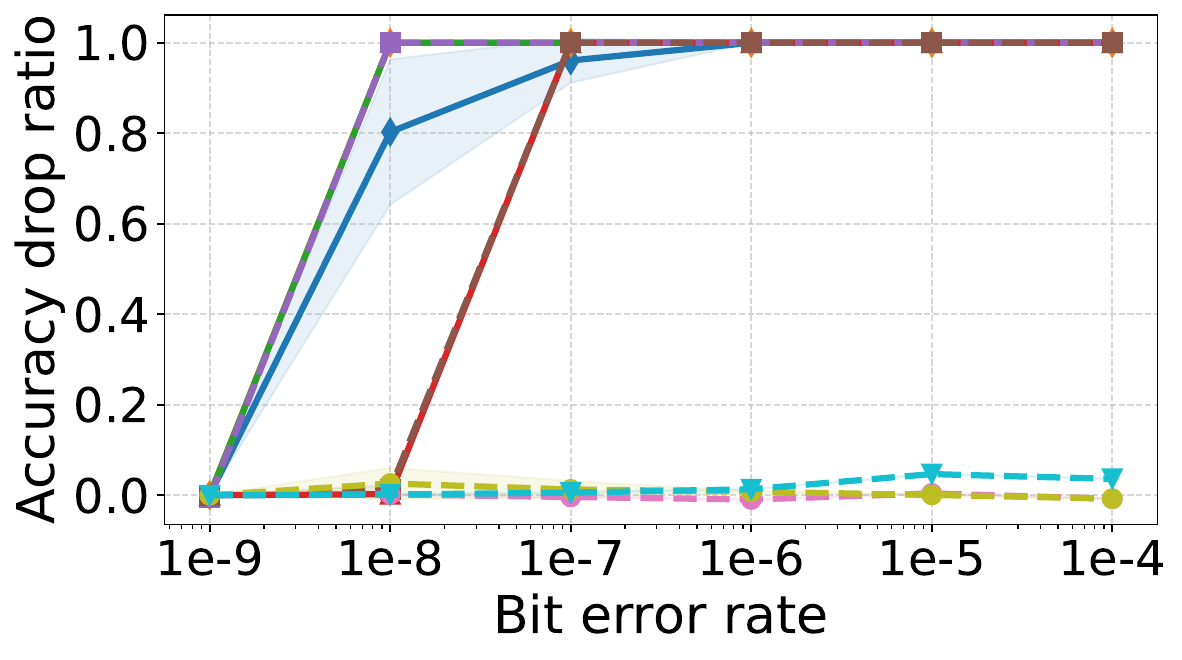}\label{fig:LLaMA1}}

\includegraphics[width=0.78\textwidth]{legend_nlp.pdf}

\caption{Model-wise soft-error resilience evaluation across language models for
NLU tasks (SST-2 and QNLI) and generative AI under bit error rates ranging from
$10^{-9}$ to $10^{-4}$.}
\label{fig:modelwise_language}
\end{figure*}

\subsection{Model-wise Error Resilience Evaluation}
\noindent\textbf{Observation 3: Different model architectures indicate diverse
error resilience across BF/FP16, FP8 and MX quantization formats.}

The error resilience evaluation of quantized DNN models for image
classification is presented in Fig.~\ref{fig:swin} to Fig.~\ref{fig:mobilenet}.
Here, we mainly focus on the error resilience comparison between
transformer-based models, such as ViT and Swin models, and CNN-based
architectures, including ResNet, DenseNet, and MobileNet models. To
comprehensively compare the error resilience of vision models, we set a
threshold of critical BER with the accuracy drop ratio higher than 0.25 to
quantitatively analyze their soft error robustness.


We evaluate the architecture-wise error resilience by comparing the critical
BER of different DNN models. According to our investigation, the BF/FP16
quantized ViT Large models showcase high soft error sensitivity compared with
other DNN models, while the BF/FP16 quantized Swin and ResNet18 models
demonstrate superior error resilience than other DNN models. Meanwhile, most
of the FP8 and MXFP8 quantized DNN models exhibit the same level of error
resilience against soft errors, with the critical BER lying in the range of
$(10^{-7}, 10^{-6})$. This observation may indicate that, although
transformer-based architectures have higher robustness to quantization
deviations than CNN-based architectures, the quantized transformer-based
architectures have a similar level of error resilience to the CNN-based
architectures.

\noindent\textbf{Observation 4: For the semantic segmentation tasks, different
model indicates diverse resilience.}

The error resilience evaluation of different quantized semantic segmentation
models is presented in Fig.~\ref{fig:deeplab} to Fig.~\ref{fig:lraspp}. Here,
the DeepLab and FCN have the same backbone ResNet50 architecture, while LRASPP
employs the MobileNet as backbone for semantic segmentation tasks. When models
share the same backbone architecture, the DeepLab model demonstrates a similar
level of error resilience as the FCN model. In contrast, the LRASPP model,
which has significantly fewer parameters, exhibits higher resilience to
errors. 

\noindent\textbf{Observation 5: Object detection models are highly vulnerable
to soft errors, but MX formats prevent catastrophic collapse.}

\begin{figure}[!t]
\centering
\includegraphics[width=0.99\columnwidth]{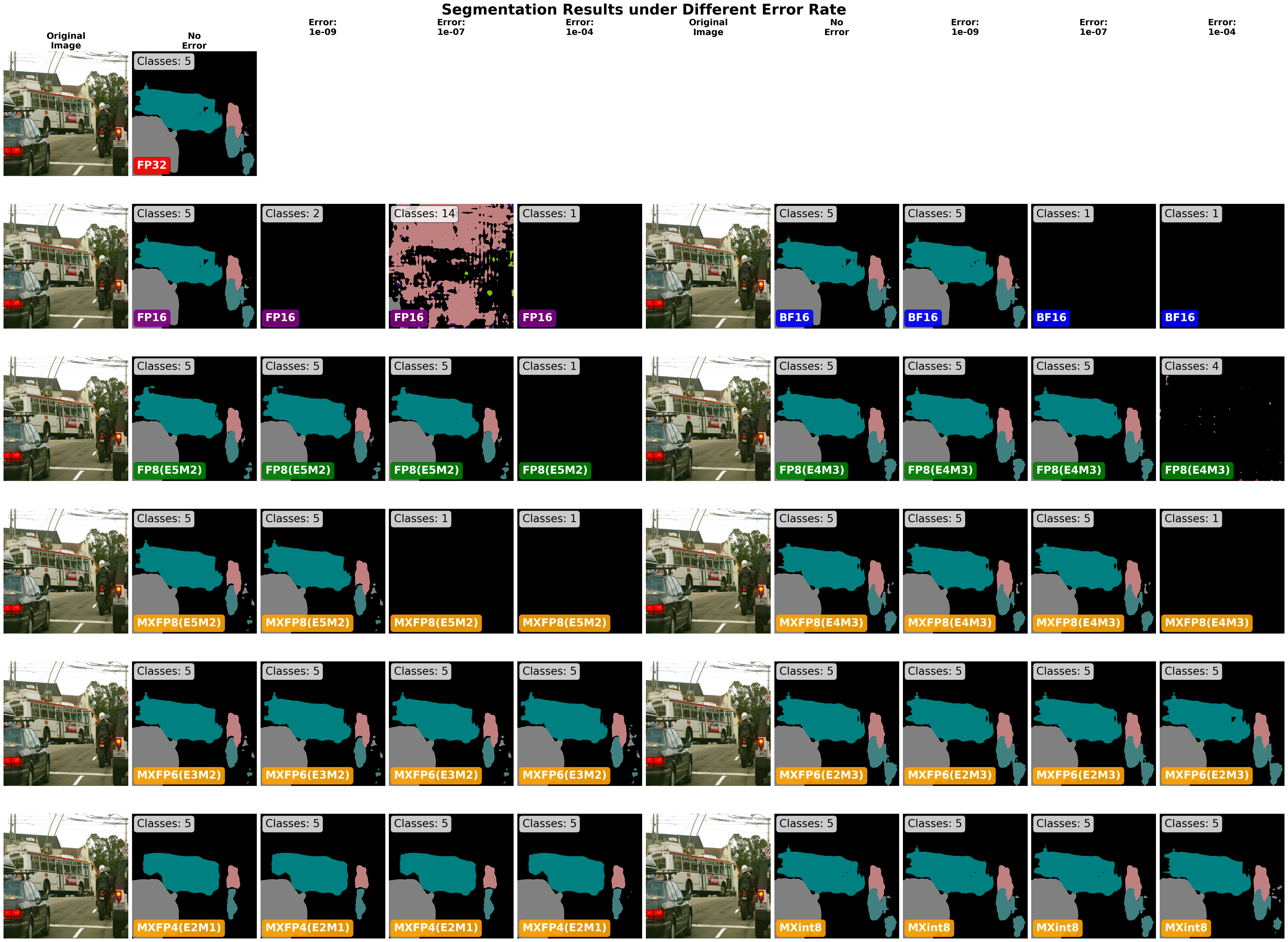}
\caption{Qualitative segmentation results of FCN under increasing bit error
rates (BERs).}
\label{fig:seg_visual}
\end{figure}

\begin{figure}[!t]
\centering
\includegraphics[width=0.99\columnwidth]{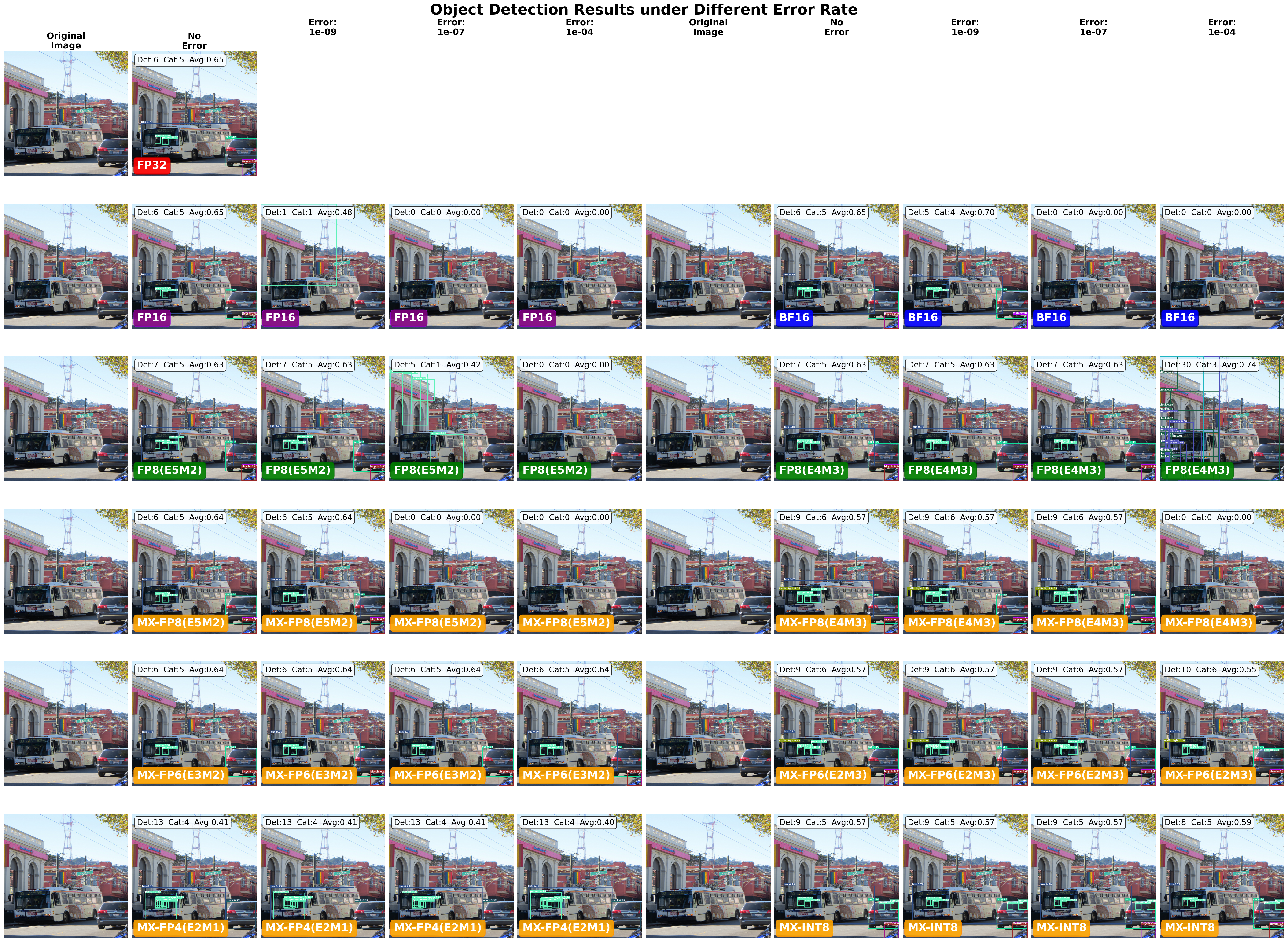}
\caption{Qualitative object detection results of FCOS under increasing bit
error rates (BERs).}
\label{fig:det_visual}
\end{figure}

Beyond classification and segmentation, we evaluate the model-wise error
resilience of object detection in Fig.~\ref{fig:fcos} to Fig.~\ref{fig:retinanet}, which is among the most sensitive vision
tasks because it jointly regresses bounding boxes and predicts class
confidences. To provide intuitive, deployment-relevant evidence, we conduct a
qualitative study on representative road-scene images, scenarios common in
safety-critical applications such as autonomous driving and traffic
surveillance. The qualitative segmentation and detection outputs under
increasing BERs are shown in Fig.~\ref{fig:seg_visual} and
Fig.~\ref{fig:det_visual}, respectively. For conventional formats such as
FP16, BF16, and FP8, even moderate BERs cause substantial degradation:
segmentation maps lose semantic consistency, with foreground objects becoming
fragmented or disappearing, while detection outputs exhibit missing objects,
unstable bounding boxes, and spurious predictions with abnormal confidence
scores, eventually collapsing into excessive false positives or no valid
detections. In contrast, MXINT8, MXFP6, and MXFP4 preserve major object
boundaries, stable bounding-box localization, and consistent class predictions
across a wide range of BERs, with only gradual degradation, largely avoiding
catastrophic failure. Note that MXFP4 appears in this qualitative comparison
solely to illustrate the bounded-range mechanism; given its substantial
error-free accuracy loss, MXFP6 and MXINT8 remain the recommended formats for
deployment. These observations indicate that the more resilient MX formats can substantially mitigate catastrophic degradation and preserve more stable structured outputs under soft errors.

\noindent\textbf{Observation 6: NLU models exhibit broadly comparable
soft-error resilience, among which BERT exhibits a
comparable level to GPT-2, while the quantization format has a more pronounced
impact than the model architecture. }

Furthermore, we evaluate the error resilience of quantized DNN models for NLU
tasks, and the experimental results are indicated in Fig.~\ref{fig:bert_sst2}
to Fig.~\ref{fig:roberta_qnli}. These models exhibit broadly similar degradation trends under soft
errors, although their critical BERs vary across numerical formats and tasks.
For FP16, BF16, FP8, and MXFP8, noticeable accuracy degradation generally
emerges when the BER reaches the range of $10^{-8}$ to $10^{-6}$, with
FP8(E4M3) tending to tolerate higher BERs than several other floating-point
formats in multiple cases. We also observe that the
BERT and GPT-2 models exhibit a similar level of error resilience. In
particular, the BF/FP16 quantized BERT and GPT-2 models have critical BER lying
in the range of $(10^{-8}, 10^{-7})$ and BERT and GPT-2 in FP8/MXFP8
quantization formats have critical BER within the range of
$(10^{-7}, 10^{-6})$. 

In contrast, MXFP6 and MXINT8 consistently maintain near-zero accuracy drop
across all four language models on both SST-2 and QNLI, demonstrating
substantially higher soft-error resilience than the FP16, BF16, FP8, and
MXFP8 formats. These results suggest that, for the evaluated NLU workloads,
the choice of numerical format has a stronger influence on soft-error
resilience than the choice of language-model architecture.

\noindent\textbf{Observation 7: LLMs exhibit substantially higher sensitivity
to soft errors under conventional floating-point and MXFP8 formats, while
MXFP6 and MXINT8 consistently provide strong resilience across different model
scales.}

We further evaluate the soft-error resilience of three LLaMA models with
different scales, including LLaMA-3.2-1B, LLaMA-3.2-3B, and LLaMA-3.1-8B, as
shown in Fig.~\ref{fig:LLaMA1}--Fig.~\ref{fig:LLaMA8}. Compared with the NLU
models, the evaluated LLMs exhibit substantially higher sensitivity under
FP16, BF16, FP8, and MXFP8 formats. For most of these formats, the accuracy
drop increases sharply when the BER reaches approximately $10^{-9}$ to
$10^{-8}$ and rapidly approaches complete performance degradation as the BER
further increases. Among them, FP8(E4M3) generally exhibits relatively higher
resilience, delaying severe degradation to approximately $10^{-7}$ in several
cases.

In contrast, MXFP6 and MXINT8 consistently maintain near-zero accuracy drop
across the entire BER range from $10^{-9}$ to $10^{-4}$ for all three LLaMA
models. Although minor differences can be observed among the 1B, 3B, and 8B
models under the more vulnerable formats, their overall resilience trends
remain highly consistent. These results further demonstrate that the numerical
format is a dominant factor in determining LLM soft-error resilience, and that
MXFP6 and MXINT8 can substantially suppress the catastrophic degradation
observed with higher-dynamic-range floating-point formats.

\begin{figure*}[!t]
\centering

\begin{minipage}[t]{0.3\textwidth}
\centering
\includegraphics[width=\linewidth]{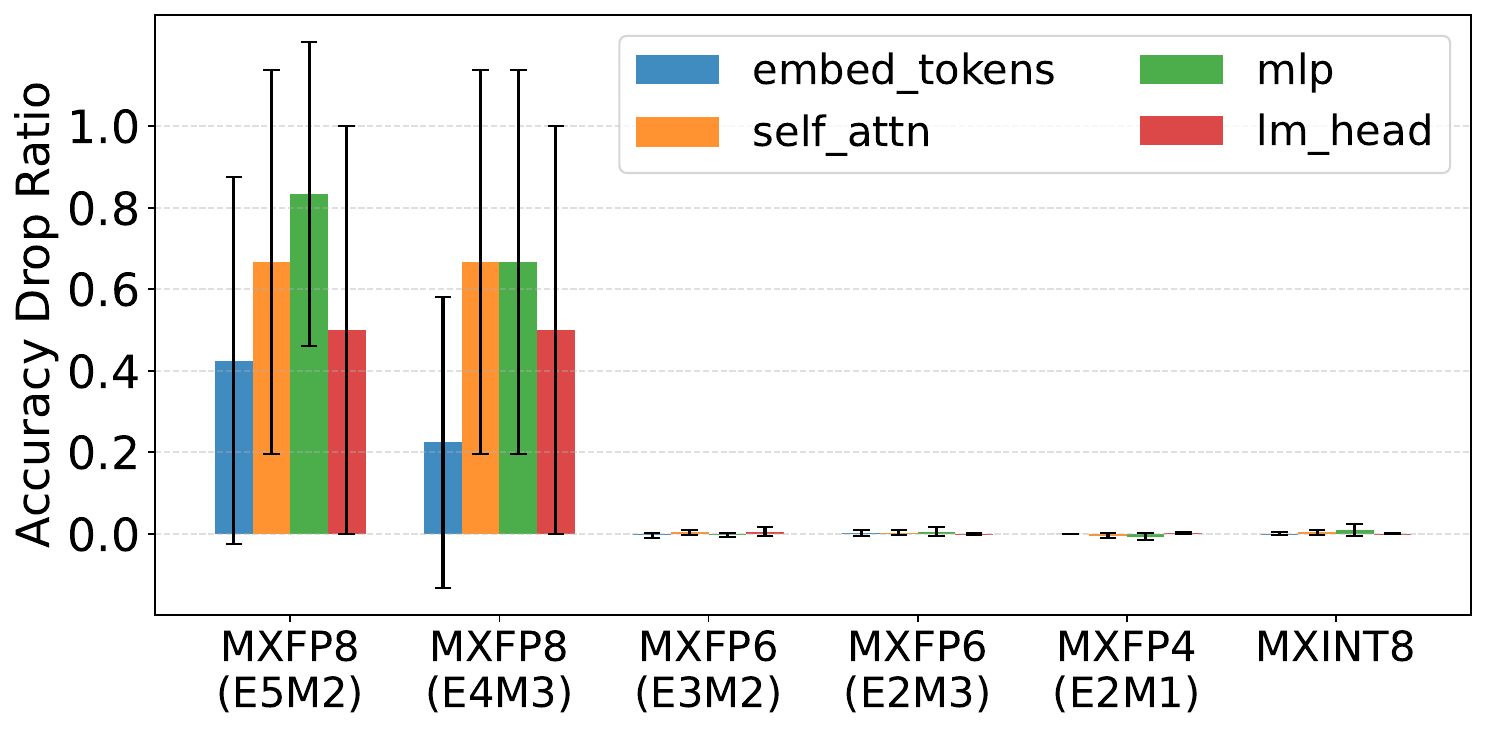}
{\small (a) LLaMA - 1B}
\end{minipage}\hfill
\begin{minipage}[t]{0.3\textwidth}
\centering
\includegraphics[width=\linewidth]{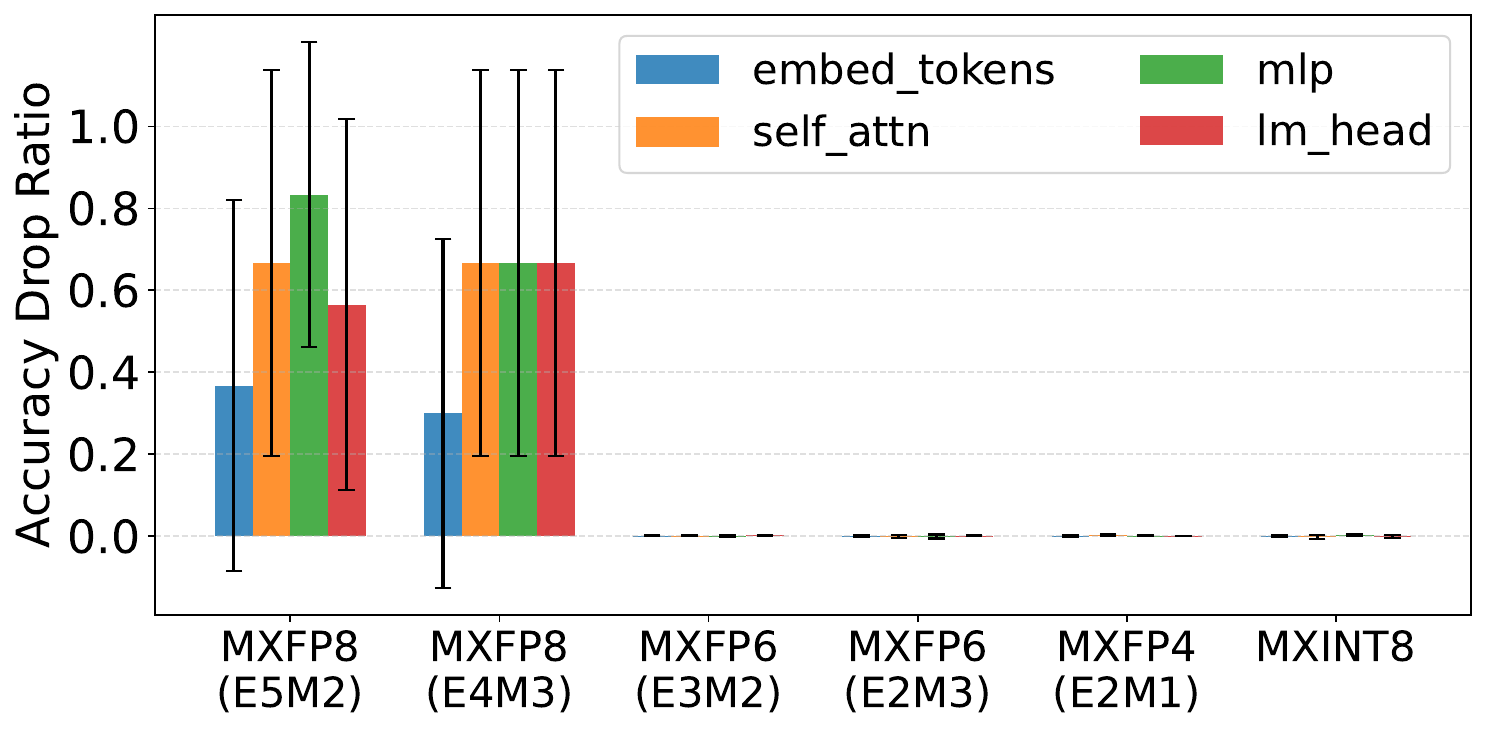}
{\small (b) LLaMA - 3B}
\end{minipage}\hfill
\begin{minipage}[t]{0.3\textwidth}
\centering
\includegraphics[width=\linewidth]{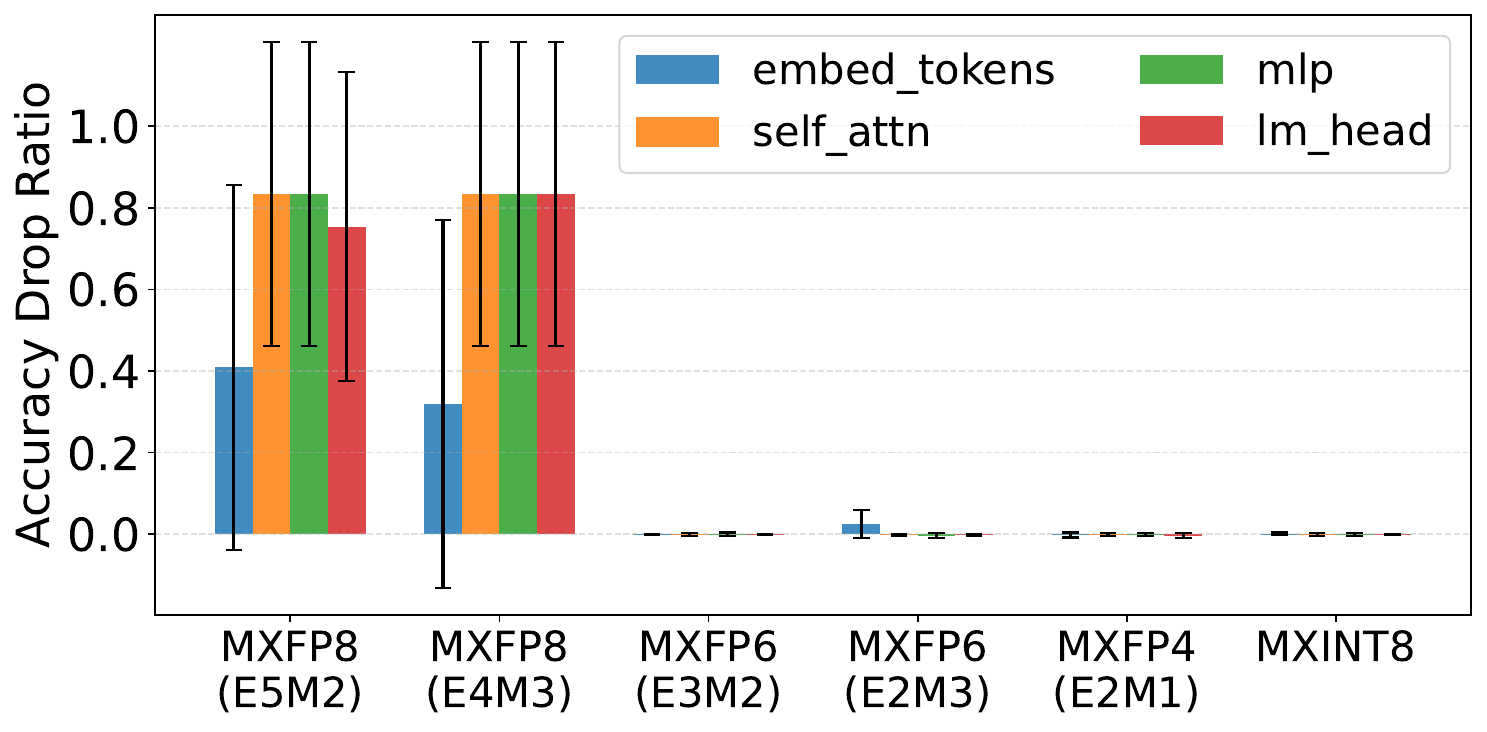}
{\small (c) LLaMA - 8B}
\end{minipage}
\caption{Component-wise error resilience evaluation across three LLaMA models under soft error injection with BER ranging from $10^{-9}$ to $10^{-4}$.}
\label{fig:LLaMA_resilience}
\end{figure*}

\subsection{Component-wise Error Resilience Evaluation}
\noindent\textbf{Observation 8: Component-wise soft error sensitivity is pronounced under MXFP8, with \texttt{mlp} being the most vulnerable and \texttt{embed\_tokens} the most resilient, while MXFP6 and MXINT8 consistently suppress component-level degradation across different scales.}

To investigate how numerical faults propagate across different architectural
components, we conduct a component-wise error resilience evaluation on three
LLaMA models with different scales (1B, 3B, and 8B). We inject controlled
bit-flip errors into four critical components, including the embedding layer
(\texttt{embed\_tokens}), self-attention blocks (\texttt{self\_attn}), MLP
layers (\texttt{mlp}), and the output projection (\texttt{lm\_head}), under
multiple MX quantization formats.

As shown in Fig.~\ref{fig:LLaMA_resilience}, the MX quantization format plays a critical role in LLM
soft-error resilience. For MXFP8, clear component-dependent sensitivity can be
observed across all three model scales. In particular, the
\texttt{embed\_tokens} component consistently exhibits the highest resilience
among the evaluated components, with average accuracy drop ratios of 32.43\%,
33.28\%, and 36.45\% for the 1B, 3B, and 8B models, respectively. In contrast,
the \texttt{mlp} component is the most error-sensitive, incurring average
accuracy drop ratios of 75.00\%, 73.92\%, and 83.33\%, respectively. The
\texttt{self\_attn} component also exhibits relatively high sensitivity,
whereas the \texttt{lm\_head} generally shows intermediate degradation.
Despite these component-wise differences, the three LLaMA models exhibit
similar overall trends, indicating that the observed sensitivity pattern is
largely consistent across model scales.

In contrast to MXFP8, MXFP6 and MXINT8 provide substantially stronger
soft-error resilience across all evaluated components. MXFP6 achieves only a
0.18\% average accuracy drop across the three LLaMA models, while MXINT8
further reduces the average drop to 0.09\%, exhibiting the highest overall
resilience. These results indicate that the numerical format has a more
pronounced impact on LLM soft-error resilience than model scale, while
component-level sensitivity becomes particularly evident under the more
vulnerable MXFP8 format. Overall, MXFP6 and MXINT8 effectively suppress the
large component-wise performance degradation observed with MXFP8 and provide
consistently robust behavior across embedding, attention, MLP, and output
layers.

\section{Discussion}
\subsection{Why MXFP6 and MXINT8 Are More Resilient}
Across all tasks in Section~V, MXFP6 and MXINT8 consistently exhibit the
highest soft-error resilience. We attribute this to three coupled properties
of their numerical structure.

\emph{Bounded dynamic range.} As reported in Table~\ref{tab:range1}, MXFP6 and MXINT8 generally provide substantially narrower and bounded dynamic ranges than MXFP8(E5M2), whose representable range extends to approximately [-57344, 57344]. For example, MXFP6(E2M3) is bounded within [-7.5, 7.5], while MXINT8 is bounded within approximately [-1.98, 1.98]. A bounded dynamic range limits the maximum magnitude of a corrupted value, reducing the likelihood that a single bit flip produces an extreme parameter value that dominates subsequent computation. The resulting perturbations remain
\emph{unexceptional} in the sense of Section~III-B. In contrast, wide-range
floating-point formats allow a corrupted exponent or sign bit to produce an
extreme value that propagates and amplifies through subsequent layers, causing
the abrupt accuracy collapse observed for FP16, BF16, FP8, and MXFP8.

\emph{Absence of NaN/Inf encodings.} Standard floating-point formats reserve
bit patterns for NaN and Inf; a bit flip landing on these patterns injects a
value that contaminates every downstream computation it touches. As
Table~\ref{tab:range1} shows, MXFP6, MXFP4, and MXINT8 encode zero such
special values, eliminating this entire class of catastrophic, error-amplifying
faults. Note that although MXFP4 shares this structural advantage, it is not
among our recommended formats: as established in Observation~1, its restricted
representation capacity already sacrifices too much error-free accuracy, so
the practical recommendation of this paper is MXFP6 and MXINT8.
This interpretation is also consistent with the qualitative results in Fig.~\ref{fig:seg_visual} and Fig.~\ref{fig:det_visual}, where MX formats preserve more stable segmentation maps and detection outputs, while conventional formats degenerate into blank or spurious predictions.

\emph{Block-wise shared exponent.} MX formats assign one exponent to a block of
values and encode each element with a low-bit mantissa. A flip in a mantissa
bit therefore perturbs only a single element by a bounded amount, and because
the exponent is amortized across many values, the probability that one
corrupted bit triggers a catastrophic deviation is lower than in formats that
store an independent exponent per value. This block-scaling effect explains why
MXINT8, whose integer mantissa maximizes the fraction of bits devoted to
bounded magnitude, is the most resilient format across components in
Section~V-D, while MXFP6 offers a favorable robustness--efficiency balance.

\subsection{Implications for Deployment}
Our results show that the choice of numerical format alone, without
additional redundancy, error-correcting codes, or retraining, can jointly
reduce model footprint and substantially improve soft-error resilience. For
memory-constrained and reliability-sensitive deployments, such as autonomous
perception and edge AI systems, MXINT8 is preferable when robustness is the
primary concern, whereas MXFP6 provides a favorable trade-off between
resilience and storage efficiency.

The component-wise results in Section~V-D further show that fault sensitivity
is non-uniform across different LLM components, particularly under MXFP8.
Specifically, the \texttt{mlp} and \texttt{self\_attn} components exhibit
higher sensitivity, while \texttt{embed\_tokens} is comparatively more
resilient. This observation motivates mixed-format deployment strategies in
which more error-sensitive components are assigned more robust numerical
formats, while resilient components are quantized more aggressively to reduce
memory and computational overhead. Such component-aware format selection
provides a promising direction for improving deployment efficiency without
substantially compromising model reliability.


\section{Conclusion and Future Work}
In this paper, we present MXEI, a soft-error evaluation framework for systematically characterizing the resilience of DNN models quantized with microscaling (MX) data formats. Using MXEI, we conduct large-scale fault-injection experiments across twenty-one vision, NLU, and LLM models covering image classification, semantic segmentation, object detection, natural language understanding, and MMLU tasks. Our results show that soft error resilience is strongly dependent on the underlying numerical format. While MXFP8 can remain vulnerable to bit-level faults, MXFP6 and MXINT8 consistently provide substantially higher resilience than conventional FP16, BF16, and FP8 formats while maintaining competitive error-free accuracy. In particular, MXFP6 and MXINT8 exhibit near-zero degradation across most evaluated models and benchmarks, demonstrating that reduced-precision formats can simultaneously improve memory efficiency and intrinsic fault resilience when their numerical ranges and encodings are carefully designed. Our model-wise evaluations further reveal that different architectures exhibit distinct sensitivity patterns, whereas the LLM studies show that numerical format has a stronger influence on resilience than model scale. At the component level, MXFP8 exposes pronounced sensitivity differences, with MLP layers being the most vulnerable and embedding layers comparatively more resilient, while MXFP6 and MXINT8 largely suppress such component-level degradation. These findings highlight numerical format selection as an important design dimension for reliable and efficient AI deployment. In future work, we plan to explore component-aware mixed-format quantization and hardware-aware protection strategies that selectively assign more resilient formats to fault-sensitive components, further improving the efficiency--reliability trade-off of quantized AI systems.


\section*{Acknowledgment}
The authors used OpenAI ChatGPT to assist with language editing and improving the clarity and readability of portions of the manuscript. All technical content, experimental results, analyses, and conclusions were developed and verified by the authors.

\clearpage
\bibliographystyle{IEEEtran}
\bibliography{main}

@inproceedings{sullivan2021characterizing,
  title={Characterizing and mitigating soft errors in gpu dram},
  author={Sullivan, Michael B and others},
  booktitle={MICRO-54: 54th Annual IEEE/ACM International Symposium on Microarchitecture},
  pages={641--653},
  year={2021}
}

@article{rouhani2023microscaling,
  title={Microscaling data formats for deep learning},
  author={Rouhani, Bita Darvish and Zhao, Ritchie and More, Ankit and Hall, Mathew and Khodamoradi, Alireza and Deng, Summer and Choudhary, Dhruv and Cornea, Marius and Dellinger, Eric and Denolf, Kristof and others},
  journal={arXiv preprint arXiv:2310.10537},
  year={2023}
}

@inproceedings{wang2025mxblas,
  title={MXBLAS: Accelerating 8-bit Deep Learning with a Unified Micro-Scaled GEMM Library},
  author={Wang, Weihu and others},
  booktitle={Proceedings of the International Conference for High Performance Computing, Networking, Storage and Analysis},
  pages={1590--1603},
  year={2025}
}

@article{russakovsky2015imagenet,
  title={Imagenet large scale visual recognition challenge},
  author={Russakovsky, Olga and others},
  journal={International journal of computer vision},
  volume={115},
  number={3},
  pages={211--252},
  year={2015},
  publisher={Springer}
}

@inproceedings{he2016deep,
  title={Deep residual learning for image recognition},
  author={He, Kaiming and others},
  booktitle={Proceedings of the IEEE conference on computer vision and pattern recognition},
  pages={770--778},
  year={2016}
}

@inproceedings{huang2017densely,
  title={Densely connected convolutional networks},
  author={Huang, Gao and Liu, Zhuang and Van Der Maaten, Laurens and Weinberger, Kilian Q},
  booktitle={Proceedings of the IEEE conference on computer vision and pattern recognition},
  pages={4700--4708},
  year={2017}
}

@article{howard2017mobilenets,
  title={Mobilenets: Efficient convolutional neural networks for mobile vision applications},
  author={Howard, Andrew G and others},
  journal={arXiv preprint arXiv:1704.04861},
  year={2017}
}

@inproceedings{lin2014microsoft,
  title={Microsoft coco: Common objects in context},
  author={Lin, Tsung-Yi and others},
  booktitle={European conference on computer vision},
  pages={740--755},
  year={2014},
  organization={Springer}
}

@article{chen2017rethinking,
  title={Rethinking atrous convolution for semantic image segmentation},
  author={Chen, Liang-Chieh and Papandreou, George and Schroff, Florian and Adam, Hartwig},
  journal={arXiv preprint arXiv:1706.05587},
  year={2017}
}

@inproceedings{howard2019searching,
  title={Searching for mobilenetv3},
  author={Howard, Andrew and others},
  booktitle={Proceedings of the IEEE/CVF international conference on computer vision},
  pages={1314--1324},
  year={2019}
}

@inproceedings{long2015fully,
  title={Fully convolutional networks for semantic segmentation},
  author={Long, Jonathan and Shelhamer, Evan and Darrell, Trevor},
  booktitle={Proceedings of the IEEE conference on computer vision and pattern recognition},
  pages={3431--3440},
  year={2015}
}

@article{ren2015faster,
  title={Faster r-cnn: Towards real-time object detection with region proposal networks},
  author={Ren, Shaoqing and He, Kaiming and Girshick, Ross and Sun, Jian},
  journal={Advances in neural information processing systems},
  volume={28},
  year={2015}
}

@inproceedings{lin2017focal,
  title={Focal loss for dense object detection},
  author={Lin, Tsung-Yi and Goyal, Priya and Girshick, Ross and He, Kaiming and Doll{\'a}r, Piotr},
  booktitle={Proceedings of the IEEE international conference on computer vision},
  pages={2980--2988},
  year={2017}
}

@inproceedings{tian2019fcos,
  title={Fcos: Fully convolutional one-stage object detection},
  author={Tian, Zhi and Shen, Chunhua and Chen, Hao and He, Tong},
  booktitle={Proceedings of the IEEE/CVF international conference on computer vision},
  pages={9627--9636},
  year={2019}
}

@inproceedings{wen2023humanoid,
  title={Humanoid robot control system based on human pose detection},
  author={Wen, Jinghao and Feng, Xuran and Zhang, Qirui and Yuan, Hongye and Peng, Xi},
  booktitle={Third International Conference on Control and Intelligent Robotics (ICCIR 2023)},
  volume={12940},
  pages={283--290},
  year={2023},
  organization={SPIE}
}

@article{xue2023soft,
  title={Soft error reliability analysis of vision transformers},
  author={Xue, Xinghua and Liu, Cheng and Wang, Ying and Yang, Bing and Luo, Tao and Zhang, Lei and Li, Huawei and Li, Xiaowei},
  journal={IEEE Transactions on Very Large Scale Integration (VLSI) Systems},
  volume={31},
  number={12},
  pages={2126--2136},
  year={2023},
  publisher={IEEE}
}

@article{liu2024lightweight,
  title={Lightweight deep learning for resource-constrained environments: A survey},
  author={Liu, Hou-I and Galindo, Marco and Xie, Hongxia and Wong, Lai-Kuan and Shuai, Hong-Han and Li, Yung-Hui and Cheng, Wen-Huang},
  journal={ACM Computing Surveys},
  volume={56},
  number={10},
  pages={1--42},
  year={2024},
  publisher={ACM New York, NY}
}

@inproceedings{rakin2019bit,
  title={Bit-flip attack: Crushing neural network with progressive bit search},
  author={Rakin, Adnan Siraj and He, Zhezhi and Fan, Deliang},
  booktitle={Proceedings of the IEEE/CVF International Conference on Computer Vision},
  pages={1211--1220},
  year={2019}
}

@inproceedings{dong2023one,
  title={One-bit flip is all you need: When bit-flip attack meets model training},
  author={Dong, Jianshuo and Qiu, Han and Li, Yiming and Zhang, Tianwei and Li, Yuanjie and Lai, Zeqi and Zhang, Chao and Xia, Shu-Tao},
  booktitle={Proceedings of the IEEE/CVF International Conference on Computer Vision},
  pages={4688--4698},
  year={2023}
}

@software{torchvision2016,
    title        = {TorchVision: PyTorch's Computer Vision library},
    author       = {TorchVision maintainers and contributors},
    year         = 2016,
    journal      = {GitHub repository},
    publisher    = {GitHub},
    howpublished = {\url{https://github.com/pytorch/vision}}
}

@inproceedings{hong2019terminal,
  title={Terminal brain damage: Exposing the graceless degradation in deep neural networks under hardware fault attacks},
  author={Hong, Sanghyun and others},
  booktitle={28th USENIX Security Symposium (USENIX Security 19)},
  pages={497--514},
  year={2019}
}

@article{micikevicius2022fp8,
  title={Fp8 formats for deep learning},
  author={Micikevicius, Paulius and others},
  journal={arXiv preprint arXiv:2209.05433},
  year={2022}
}

@article{lyons1962use,
  title={The use of triple-modular redundancy to improve computer reliability},
  author={Lyons, Robert E and Vanderkulk, Wouter},
  journal={IBM journal of research and development},
  volume={6},
  number={2},
  pages={200--209},
  year={1962},
  publisher={IBM}
}

@article{dosovitskiy2020image,
  title={An image is worth 16x16 words: Transformers for image recognition at scale},
  author={Dosovitskiy, Alexey},
  journal={arXiv preprint arXiv:2010.11929},
  year={2020}
}

@inproceedings{devlin2019bert,
  title={Bert: Pre-training of deep bidirectional transformers for language understanding},
  author={Devlin, Jacob and Chang, Ming-Wei and Lee, Kenton and Toutanova, Kristina},
  booktitle={Proceedings of the 2019 conference of the North American chapter of the association for computational linguistics: human language technologies, volume 1 (long and short papers)},
  pages={4171--4186},
  year={2019}
}

@article{wang2018glue,
  title={GLUE: A multi-task benchmark and analysis platform for natural language understanding},
  author={Wang, Alex and Singh, Amanpreet and Michael, Julian and Hill, Felix and Levy, Omer and Bowman, Samuel R},
  journal={arXiv preprint arXiv:1804.07461},
  year={2018}
}

@article{liu2019roberta,
  title={Roberta: A robustly optimized bert pretraining approach},
  author={Liu, Yinhan and others},
  journal={arXiv preprint arXiv:1907.11692},
  year={2019}
}

@article{sanh2019distilbert,
  title={DistilBERT, a distilled version of BERT: smaller, faster, cheaper and lighter},
  author={Sanh, Victor and Debut, Lysandre and Chaumond, Julien and Wolf, Thomas},
  journal={arXiv preprint arXiv:1910.01108},
  year={2019}
}

@article{radford2019language,
  title={Language models are unsupervised multitask learners},
  author={Radford, Alec and Wu, Jeffrey and Child, Rewon and Luan, David and Amodei, Dario and Sutskever, Ilya and others},
  journal={OpenAI blog},
  volume={1},
  number={8},
  pages={9},
  year={2019}
}

@inproceedings{liu2021swin,
  title={Swin transformer: Hierarchical vision transformer using shifted windows},
  author={Liu, Ze and Lin, Yutong and Cao, Yue and Hu, Han and Wei, Yixuan and Zhang, Zheng and Lin, Stephen and Guo, Baining},
  booktitle={Proceedings of the IEEE/CVF international conference on computer vision},
  pages={10012--10022},
  year={2021}
}

@article{wolf2019huggingface,
  title={Huggingface's transformers: State-of-the-art natural language processing},
  author={Wolf, Thomas and others},
  journal={arXiv preprint arXiv:1910.03771},
  year={2019}
}

@inproceedings{tambe2020algorithm,
  title={Algorithm-hardware co-design of adaptive floating-point encodings for resilient deep learning inference},
  author={Tambe, Thierry and others},
  booktitle={2020 57th ACM/IEEE Design Automation Conference (DAC)},
  pages={1--6},
  year={2020},
  organization={IEEE}
}

@inproceedings{li2020defending,
  title={Defending bit-flip attack through dnn weight reconstruction},
  author={Li, Jingtao and others},
  booktitle={2020 57th ACM/IEEE Design Automation Conference (DAC)},
  pages={1--6},
  year={2020},
  organization={IEEE}
}

@inproceedings{reagen2018ares,
  title={Ares: A framework for quantifying the resilience of deep neural networks},
  author={Reagen, Brandon and others},
  booktitle={DAC},
  year={2018}
}

@inproceedings{mahmoud2022goldeneye,
  title={Goldeneye: A platform for evaluating emerging numerical data formats in dnn accelerators},
  author={Mahmoud, Abdulrahman and others},
  booktitle={2022 52nd Annual IEEE/IFIP International Conference on Dependable Systems and Networks (DSN)},
  pages={206--214},
  year={2022},
  organization={IEEE}
}

@inproceedings{mahmoud2020pytorchfi,
  title={Pytorchfi: A runtime perturbation tool for dnns},
  author={Mahmoud, Abdulrahman and others},
  booktitle={2020 50th Annual IEEE/IFIP International Conference on Dependable Systems and Networks Workshops (DSN-W)},
  pages={25--31},
  year={2020},
  organization={IEEE}
}

@inproceedings{ganapathy2019killi,
  title={Killi: Runtime fault classification to deploy low voltage caches without MBIST},
  author={Ganapathy, Shrikanth and Kalamatianos, John and Beckmann, Bradford M and Raasch, Steven and Szafaryn, Lukasz G},
  booktitle={2019 IEEE International Symposium on High Performance Computer Architecture (HPCA)},
  pages={304--316},
  year={2019},
  organization={IEEE}
}

@article{gholami2024ai,
  title={AI and memory wall},
  author={Gholami, Amir and Yao, Zhewei and Kim, Sehoon and Hooper, Coleman and Mahoney, Michael W and Keutzer, Kurt},
  journal={IEEE Micro},
  year={2024},
  publisher={IEEE}
}

@article{lo2024nanoscaling,
  title={Nanoscaling Floating-Point (NxFP): NanoMantissa, Adaptive Microexponents, and Code Recycling for Direct-Cast Compression of Large Language Models},
  author={Lo, Yun-Chen and Wei, Gu-Yeon and Brooks, David},
  journal={arXiv preprint arXiv:2412.19821},
  year={2024}
}

@inproceedings{mudigere2022software,
  title={Software-hardware co-design for fast and scalable training of deep learning recommendation models},
  author={Mudigere, Dheevatsa and Hao, Yuchen and Huang, Jianyu and Jia, Zhihao and Tulloch, Andrew and Sridharan, Srinivas and Liu, Xing and Ozdal, Mustafa and Nie, Jade and Park, Jongsoo and others},
  booktitle={Proceedings of the 49th Annual International Symposium on Computer Architecture},
  pages={993--1011},
  year={2022}
}

@article{tian2024sophisticated,
  title={Sophisticated Orchestrating Concurrent DLRM Training on CPU/GPU Platform},
  author={Tian, Rui and Jiang, Jiazhi and Du, Jiangsu and Huang, Dan and Lu, Yutong},
  journal={IEEE Transactions on Parallel and Distributed Systems},
  year={2024},
  publisher={IEEE}
}

@inproceedings{guo2023software,
  title={Software-hardware co-design of heterogeneous SmartNIC system for recommendation models inference and training},
  author={Guo, Anqi and Hao, Yuchen and Wu, Chunshu and Haghi, Pouya and Pan, Zhenyu and Si, Min and Tao, Dingwen and Li, Ang and Herbordt, Martin and Geng, Tong},
  booktitle={Proceedings of the 37th International Conference on Supercomputing},
  pages={336--347},
  year={2023}
}

@article{kalamkar2019study,
  title={A study of BFLOAT16 for deep learning training},
  author={Kalamkar, Dhiraj and Mudigere, Dheevatsa and Mellempudi, Naveen and Das, Dipankar and Banerjee, Kunal and Avancha, Sasikanth and Vooturi, Dharma Teja and Jammalamadaka, Nataraj and Huang, Jianyu and Yuen, Hector and others},
  journal={arXiv preprint arXiv:1905.12322},
  year={2019}
}

@article{stutz2022random,
  title={Random and adversarial bit error robustness: Energy-efficient and secure DNN accelerators},
  author={Stutz, David and Chandramoorthy, Nandhini and Hein, Matthias and Schiele, Bernt},
  journal={IEEE Transactions on Pattern Analysis and Machine Intelligence},
  volume={45},
  number={3},
  pages={3632--3647},
  year={2022},
  publisher={IEEE}
}

@article{dubey2024llama,
  title={The llama 3 herd of models},
  author={Dubey, Abhimanyu and Jauhri, Abhinav and Pandey, Abhinav and Kadian, Abhishek and Al-Dahle, Ahmad and Letman, Aiesha and Mathur, Akhil and Schelten, Alan and Yang, Amy and Fan, Angela and others},
  journal={arXiv preprint arXiv:2407.21783},
  year={2024}
}

@article{hendrycks2020measuring,
  title={Measuring massive multitask language understanding},
  author={Hendrycks, Dan and Burns, Collin and Basart, Steven and Zou, Andy and Mazeika, Mantas and Song, Dawn and Steinhardt, Jacob},
  journal={arXiv preprint arXiv:2009.03300},
  year={2020}
}

@inproceedings{li2024flexnn,
  title={Flexnn: Efficient and adaptive dnn inference on memory-constrained edge devices},
  author={Li, Xiangyu and Li, Yuanchun and Li, Yuanzhe and Cao, Ting and Liu, Yunxin},
  booktitle={Proceedings of the 30th Annual International Conference on Mobile Computing and Networking},
  pages={709--723},
  year={2024}
}

@article{garrett2024soft,
  title={Soft-error characterization and mitigation strategies for edge tensor processing units in space},
  author={Garrett, Tyler and Roffe, Seth and George, Alan},
  journal={IEEE Transactions on Aerospace and Electronic Systems},
  volume={60},
  number={4},
  pages={5481--5498},
  year={2024},
  publisher={IEEE}
}

@inproceedings{abich2024early,
  title={Early soft error reliability assessment of convolutional neural networks executing on resource-constrained IoT edge devices},
  author={Abich, Geancarlo and Reis, Ricardo and Ost, Luciano},
  booktitle={2024 IEEE International Test Conference (ITC)},
  pages={207--216},
  year={2024},
  organization={IEEE}
}

@inproceedings{chen2025efficientqat,
  title={Efficientqat: Efficient quantization-aware training for large language models},
  author={Chen, Mengzhao and Shao, Wenqi and Xu, Peng and Wang, Jiahao and Gao, Peng and Zhang, Kaipeng and Luo, Ping},
  booktitle={Proceedings of the 63rd Annual Meeting of the Association for Computational Linguistics (Volume 1: Long Papers)},
  pages={10081--10100},
  year={2025}
}

@article{frantar2022gptq,
  title={Gptq: Accurate post-training quantization for generative pre-trained transformers},
  author={Frantar, Elias and Ashkboos, Saleh and Hoefler, Torsten and Alistarh, Dan},
  journal={arXiv preprint arXiv:2210.17323},
  year={2022}
}

@article{lin2024awq,
  title={Awq: Activation-aware weight quantization for on-device llm compression and acceleration},
  author={Lin, Ji and Tang, Jiaming and Tang, Haotian and Yang, Shang and Chen, Wei-Ming and Wang, Wei-Chen and Xiao, Guangxuan and Dang, Xingyu and Gan, Chuang and Han, Song},
  journal={Proceedings of machine learning and systems},
  volume={6},
  pages={87--100},
  year={2024}
}

@article{lin2022device,
  title={On-device training under 256kb memory},
  author={Lin, Ji and Zhu, Ligeng and Chen, Wei-Ming and Wang, Wei-Chen and Gan, Chuang and Han, Song},
  journal={Advances in Neural Information Processing Systems},
  volume={35},
  pages={22941--22954},
  year={2022}
}

@inproceedings{wen2026improving,
  title={Improving Efficiency and Reliability of Computer Vision Models in Real-World Deployment with MX Quantization},
  author={Wen, Jinghao and Wang, Ruixuan and Wang, Shaohuang and Jiao, Xun},
  booktitle={Proceedings of the IEEE/CVF Conference on Computer Vision and Pattern Recognition},
  pages={9373--9382},
  year={2026}
}

@article{underwood2003radiation,
  author={Underwood, Craig I.},
  title={Observations of Radiation in the Space Radiation Environment
         and Its Effect on Commercial Off-the-Shelf Electronics
         in Low-Earth Orbit},
  journal={Philosophical Transactions of the Royal Society of London.
           Series A: Mathematical, Physical and Engineering Sciences},
  volume={361},
  number={1802},
  pages={193--197},
  year={2003},
  doi={10.1098/rsta.2002.1122}
}

@article{dimauro2020always,
  author={Di Mauro, Alfio and Conti, Francesco and Schiavone, Pasquale Davide
          and Rossi, Davide and Benini, Luca},
  journal={IEEE Transactions on Circuits and Systems I: Regular Papers},
  title={Always-On 674 $\mu$W@4GOP/s Error Resilient Binary Neural Networks
         With Aggressive SRAM Voltage Scaling on a 22-nm IoT End-Node},
  year={2020},
  volume={67},
  number={11},
  pages={3905--3918},
  doi={10.1109/TCSI.2020.3012576}
}

@article{zimmer2012sram,
  author={Zimmer, Brian and Toh, Seng Oon and Vo, Huy and Lee, Yunsup
          and Thomas, Olivier and Asanovi{\'c}, Krste and Nikoli{\'c}, Borivoje},
  journal={IEEE Transactions on Circuits and Systems II: Express Briefs},
  title={SRAM Assist Techniques for Operation in a Wide Voltage Range in 28-nm CMOS},
  year={2012},
  volume={59},
  number={12},
  pages={853--857},
  doi={10.1109/TCSII.2012.2231015}
}

\end{document}